\documentclass{article} 
\usepackage{iclr2027_conference,times}

\usepackage{amsmath,amsfonts,bm}

\def\eqref#1{equation~\ref{#1}}

\def\1{\bm{1}}

\DeclareMathAlphabet{\mathsfit}{\encodingdefault}{\sfdefault}{m}{sl}
\SetMathAlphabet{\mathsfit}{bold}{\encodingdefault}{\sfdefault}{bx}{n}

\usepackage{url}

\usepackage{amsmath}
\usepackage{amssymb}
\usepackage{amsthm}
\usepackage[scr=boondoxo]{mathalpha}
\usepackage{xspace}
\usepackage{enumitem}
\usepackage{graphicx}
\usepackage{booktabs}
\usepackage{adjustbox}
\usepackage{threeparttable}
\usepackage{multirow}
\usepackage{multicol}
\usepackage{makecell}
\usepackage{array}
\usepackage[dvipsnames]{xcolor}
\usepackage{soul}
\sethlcolor{violet!20!white}
\usepackage{tcolorbox}
\usepackage{colortbl}
\usepackage{tabularx} 
\usepackage[fixed]{fontawesome5}
\usepackage{microtype}
\usepackage{url}
\usepackage[colorlinks=true, allcolors=blue]{hyperref}
\usepackage{subcaption}
\usepackage{wrapfig}
\usepackage{pifont}
\usepackage{needspace}
\usepackage{titletoc}

\usepackage{todonotes}

\newcommand{\Cell}[1]{%
  \begin{minipage}[t]{\hsize}%
    #1
  \end{minipage}%
}

\newcommand{\celllist}[2]{%
  \makecell[tl]{%
    \parbox[t]{#1}{%
      \vspace{-0.5\baselineskip}%
      \begin{itemize}[leftmargin=8pt,itemsep=1pt,topsep=-1pt]
        \setlength{\itemsep}{0pt}%
        \setlength{\parskip}{0pt}%
        \setlength{\parsep}{0pt}%
        \setlength{\topsep}{2pt}%
        #2%
      \end{itemize}%
      \vspace{-0.5\baselineskip}%
    }%
  }%
}

\definecolor{gray!0.9}{gray}{0.9}

\newtheorem{theorem}{Theorem}[section]

\renewcommand{\eqref}[1]{(\ref{#1})}

\title{Geometric Decomposition of Reasoning Logic \\ in Latent Spaces}

\author{Ziwen Zhao\textsuperscript{\smash{\raisebox{-1.5pt}{\includegraphics[scale=0.03]{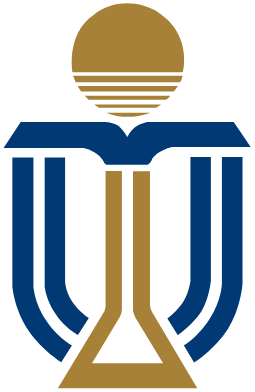}}, \raisebox{-1.5pt}{\includegraphics[scale=0.05]{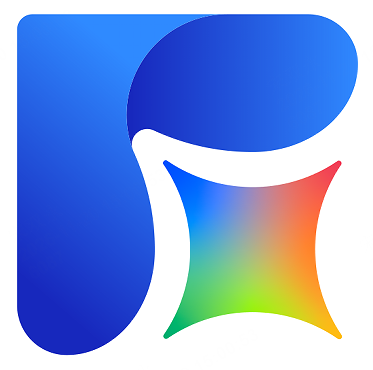}}}}, Haowei He\textsuperscript{\raisebox{-1.5pt}{\includegraphics[scale=0.05]{ico/2.png}}}, Shuangyong Song\textsuperscript{\smash{\raisebox{-1.5pt}{\includegraphics[scale=0.05]{ico/2.png}}}} \& Menglin Yang\textsuperscript{\smash{\raisebox{-1.5pt}{\includegraphics[scale=0.03]{ico/1.png}}},\faEnvelope} \\
\smash{\raisebox{-1.5pt}{\includegraphics[scale=0.03]{ico/1.png}}}The Hong Kong University of Science and Technology (Guangzhou)\\
\phantom{xx}{\fontsize{7.5pt}{8pt}\selectfont
\texttt{\{zzhao681\}@connect.hkust-gz.edu.cn}, \faEnvelope\texttt{\{menglinyang\}@hkust-gz.edu.cn} } \\
\smash{\raisebox{-1.5pt}{\includegraphics[scale=0.05]{ico/2.png}}}Xingchen AGI Lab, China Telecom \phantom{xxx}{\fontsize{7.5pt}{8pt}\selectfont \texttt{\{hehw1,songshy\}@chinatelecom.cn}}\\
}

\newif\ifannotate
\annotatefalse    

\definecolor{annRed}{RGB}{200,0,0}
\definecolor{annBlue}{RGB}{0,0,200}
\definecolor{annGreen}{RGB}{0,128,0}
\definecolor{annPurple}{RGB}{200,0,200}

\newenvironment{annR}{\ifannotate\color{annRed}\fi}{}
\newenvironment{annB}{\ifannotate\color{annBlue}\fi}{}
\newenvironment{annG}{\ifannotate\color{annGreen}\fi}{}
\newenvironment{annP}{\ifannotate\color{annPurple}\fi}{}

\iclrfinalcopy 
\begin{document}

\maketitle

\vskip -0.3in
\begin{abstract}
Latent chain-of-thought (CoT) reasoning methods train LLMs to reason with continuous latent states, reducing language CoT tokens to a small fixed budget. However, many latent reasoning methods rely solely on \textit{outcome-rewarding objectives} which mainly supervise whether the latent chain reaches an answer state while giving little guidance to the reasoning space itself. In this paper, we study latent reasoning from the perspective of \textit{global reasoning geometry}. Based on compact singular value decomposition, we introduce a \textbf{geometric decomposition} of the latent reasoning chain, separating the reasoning space into the principal direction and the orthogonal subspace. 
We empirically connect the two geometric objects with different aspects of reasoning logic: the principal direction is associated with the core logical form, while the orthogonal subspace is associated with semantic transitional logic in reasoning. 
Furthermore, we propose a \textbf{geometric decomposition-based auxiliary objective} for distillation-based latent reasoning. It aligns the latent reasoning chain with the language CoT's principal direction, and uniformly expands the latent reasoning chain in the orthogonal subspace.
We theoretically and empirically show that outcome-rewarding models can lead to ill-conditioned reasoning as intermediate states converge to an ``ideal exit'' in the reasoning space, which harms the reasoning ability on difficult problems. In contrast, our geometric decomposition-based objective alleviates the latent chain convergence, expands the orthogonal subspace and provides richer reasoning information for answer decoding.
Experiments on Llama 3 and Qwen 3 models show $12.7\%$--$35.5\%$ average Pass@1 relative improvements over outcome-rewarding methods on difficult mathematical reasoning settings, validating its effectiveness and geometric interpretability.

\small{
\vspace{0.2em}
\faGithub Code: \url{https://github.com/Newiz430/Geometric-Decomposition}\\
\faHubspot Demo: \url{https://newiz430.github.io/Geometric-Decomposition}}
\end{abstract}

\vskip -0.1in
\section{Introduction}

Chain-of-thought (CoT) reasoning~\citep{cot} has become one of the fundamental technologies for large language models (LLMs). A recent promising direction, \textit{latent reasoning}~\citep{latentreasonsurvey1,latentreasonsurvey2}, aims to internalize such reasoning steps into continuous latent states, resembling the cognitive mode often described as ``inner speech''~\citep{innerspeech}. A specific line of work totally removes reasoning text at inference time, and fine-tunes LLMs to reason with latent states supervised by both language CoT and answers~\citep{icotkd,coconut,codi,simcot,kava,heima,selr}; we refer to this setting as latent supervised fine-tuning (latent SFT). This reduces the number of CoT tokens to a small fixed budget, achieving much higher token efficiency than language CoT.

\begin{figure}[t]
  \begin{center}
    \centerline{\includegraphics[width=0.98\textwidth]{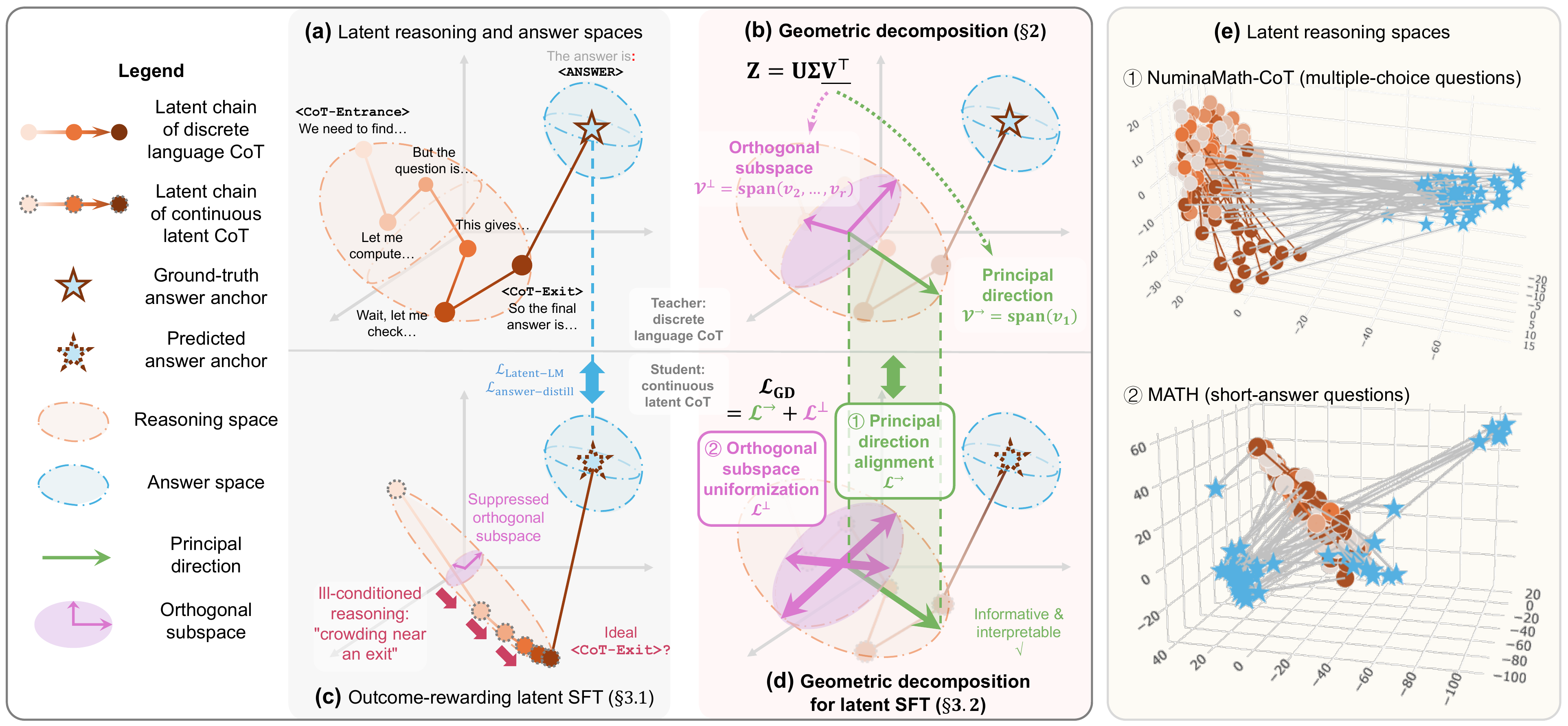}}
    \caption{
Overview of this paper.
\textbf{(a)} The latent space contains the reasoning space and the answer space. Each point in the reasoning space denotes a sentence-level reasoning step, and the answer space contains the latent states of answer anchors.
\textbf{(b)} \begin{annG}$\S$\ref{sec:gd}: 
we propose a \textbf{geometric decomposition} on the reasoning space\end{annG}: the \textbf{principal direction} $\mathcal V^{\rightarrow}$ and the \textbf{orthogonal subspace} $\mathcal V^{\perp}$. 
\textbf{(c)} \begin{annG}$\S$\ref{sec:orm}:\end{annG} outcome-rewarding latent SFT, including latent language modeling and answer distillation~\citep{codi}, induces ill-conditioned reasoning where intermediate states crowd near an ``ideal exit''. They also lead to a collapsed reasoning space as the orthogonal subspace is heavily suppressed. 
\textbf{(d)} \begin{annG}$\S$\ref{sec:gdloss}:\end{annG} our geometric decomposition-based objective consists of \ding{182} principal direction alignment and \ding{183} orthogonal subspace uniformization. It keeps the main reasoning logic in a geometric way, alleviates the crowding phenomenon and expands the orthogonal subspace.
\textbf{(e)} Visualization examples of reasoning and answer spaces (from NuminaMath-CoT and MATH; \smash{\raisebox{-1.5pt}{\includegraphics[scale=0.09]{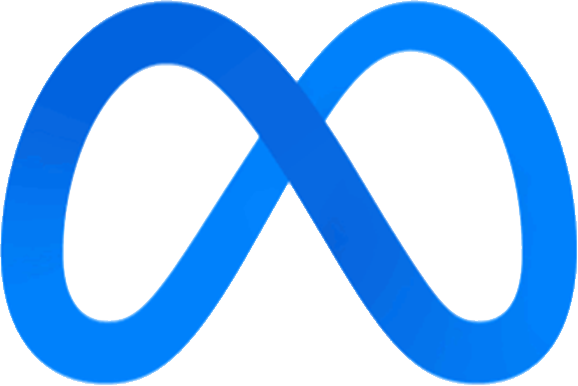}}} Llama 3.1-8B-Instruct). 
The answer space of MATH is more dispersed as its answers are more diverse numbers and expressions.
}
    \label{fig:main}
  \end{center}
  \vskip -0.5in
\end{figure}

However, a widespread concern is that many latent SFT methods work mainly on short and direct reasoning benchmarks, but struggle on more difficult reasoning problems. We argue that an important reason is their reliance solely on \textit{outcome-rewarding objectives}~\citep{orm2,outcomeexploration}, 
such as latent language modeling: they mainly supervise whether the latent chain reaches an answer state, but give little direct guidance to the reasoning space itself. 
As shown in Figure~\ref{fig:main}(a), we divide the latent space into (1) the \textit{reasoning space} with the latent states of CoT steps, and (2) the \textit{answer space} with the latent states of answer anchors, \textit{i.e.}, tokens immediately before answers. Figure~\ref{fig:main}(e) visualizes real latent spaces of two mathematical reasoning subsets, in which the reasoning and answer spaces differ clearly in location and shape. 
Based on this division, we show both empirically and theoretically that \textbf{outcome-rewarding objectives can make the latent chain converge toward a single direction}: intermediate latent states crowd near an ``ideal exit'', as illustrated in Figure~\ref{fig:main}(c). This exit could be more of an uninformative conclusion state than a guaranteed mapping to the correct anchor in the answer space. Worse still, the reasoning chain is collapsed toward the direction rather than preserving a rich reasoning trajectory; this could harm the reasoning ability on difficult problems. See $\S$\ref{app:relatedwork} for more related work.

Our aim in this paper is to find \textit{whether latent reasoning can be improved from a perspective of latent reasoning geometry.} 
Instead of the \textit{local} geometric objects like step-wise distances~\citep{reasontrajectory} and curvature~\citep{logicflow},
we study how \textit{global} geometry reflects reasoning logic. Based on compact singular value decomposition (SVD), we propose a \textbf{geometric decomposition} of a latent reasoning chain into the \textbf{principal direction} and its \textbf{orthogonal} (complement) \textbf{subspace}, as shown in Figure~\ref{fig:main}(b). Our empirical analysis suggests that \textbf{the principal direction is associated with the logical form}: it stays stable across shallow perturbations and changes when the core logical form changes. In contrast, \textbf{the orthogonal subspace is associated with semantic transitional logic} beyond the main thread. These findings make global reasoning geometry more interpretable by connecting the principal and orthogonal components to different aspects of reasoning logic. 

To ensure realizability, we further introduce \textbf{a geometric decomposition-based auxiliary objective for distillation-based latent SFT}, as shown in Figure~\ref{fig:main}(d). The objective has two aims: it aligns the principal direction of the latent reasoning chain (the student) with that of the language CoT (the teacher), and uniformly expands the student chain in the teacher's orthogonal subspace. This yields a geometry-aware, process-rewarding supervision instead of only outcome rewards. Extensive experiments show that it alleviates the crowding phenomenon, expands the orthogonal subspace and provides richer reasoning information for answer decoding. Our contributions are as follows:
\begin{itemize}[leftmargin=12pt,itemsep=1pt,topsep=2pt]
\item We analyze the reasoning geometry by introducing a geometric decomposition of latent reasoning chains. We empirically show that the principal direction is linked to the main logical form ($\S$\ref{sec:principal}), while the orthogonal subspace is associated with semantic transitions in reasoning (\S\ref{sec:orthogonal}).
\item We geometrically revisit outcome-rewarding latent SFT objectives, and theoretically show that they can cause latent chain convergence and spectral collapse during training (\S\ref{sec:orm}).
\item We propose a geometry-aware auxiliary loss, $\mathcal L_{\mathrm{GD}}$, which aligns the principal direction and uniformizes the orthogonal spectrum (\S\ref{sec:gdloss}). It mitigates the latent chain convergence and enriches the information carried by latent chains.
\item On \smash{\raisebox{-1.5pt}{\includegraphics[scale=0.09]{figures/llama.png}}} Llama 3 and \smash{\raisebox{-4pt}{\includegraphics[scale=0.08]{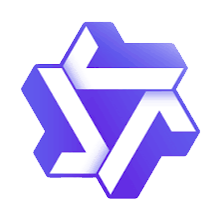}}}Qwen 3 models, our method improves Pass@1 by relatively $12.7\%$--$35.5\%$ over outcome-rewarding latent SFT methods on difficult mathematical reasoning settings, demonstrating both the effectiveness and interpretability of geometric decomposition.
\end{itemize}

\section{Geometric Decomposition of the Latent Reasoning Chain} \label{sec:gd}

\paragraph{Preliminary.}
Latent reasoning replaces the discrete language CoT with a sequence of continuous latent states. Starting from the question, the model performs fixed $K \ge 2$ latent forward passes and obtains an ordered sequence of latent reasoning states $\mathcal Z=(z_1,\ldots,z_K)$.
We call this a \textit{latent chain}. Let its row matrix form be $\mathbf Z=[z_1^\top;\ldots;z_K^\top]\in\mathbb R^{K\times d}$. 
We also define the latent chain for original language CoT following ~\cite{rema,reasonscaffold,georeason}: we split the CoT text into sentences, and take the mean-pooled latent states of tokens in the $k$-th sentence as $z_k$. This treats natural language sentences as coherent logical units for the following empirical studies. 

\paragraph{Geometric Decomposition.} 

Prior work suggests that the link between reasoning logic and representation geometry, including the intrinsic dimension, curvature and spectrum~\citep{emb2emb,logicflow,ranktrace}, is a central question for understanding and improving reasoning. 
Motivated by this view, we use the spectrum of a latent chain to analyze the geometry of latent reasoning, and introduce the following decomposition.

\begin{tcolorbox}[before skip=1mm, after skip=2mm, width=1.0\linewidth, boxsep=2mm, arc=1.5mm, left=1.5mm, right=1.5mm, top=1.5mm, bottom=1mm, colframe=blue!45!black, title={Main takeaway: geometric decomposition of the latent reasoning chain}]

By compact SVD on the centered row matrix of the latent chain $\mathbf Z-\mathbf{1}_K\bar z^\top=\mathbf U\boldsymbol{\Sigma}\mathbf V^\top=\sum_{i=1}^{r}\sigma_i u_i v_i^\top$, 
where $\bar z:=\sum_{k=1}^K z_k/K$, $\mathbf{1}_K$ is the all-one vector, $r$ is the rank of the centered matrix, and $\sigma_1\ge\cdots\ge\sigma_r>0$ are the singular values, we decompose the reasoning space $\mathcal V\subset\mathbb R^d$ into the \textbf{principal direction} $\mathcal V^\rightarrow$ and its \textbf{orthogonal (complement) subspace} $\mathcal V^\perp$:
\begin{equation} \label{eq:gd}
\mathcal V=\mathcal V^\rightarrow\oplus\mathcal V^\perp,\quad
\mathcal V^\rightarrow:=\operatorname{span}\{v_1\},\quad
\mathcal V^\perp:=\operatorname{span}\{v_2,\ldots,v_r\}=\{a\in\mathcal V:v_1^\top a=0\}
\end{equation}
\end{tcolorbox}

Next, we empirically analyze the connection between geometric decomposition and reasoning logic.

\subsection{The Principal Direction} \label{sec:principal}

The principal direction $\mathcal V^\rightarrow$ captures the direction along which the latent chain moves the most in the reasoning space. We discuss some relative details in $\S$\ref{app:pdexplain}. We conjecture that the principal direction represents the ``\textbf{main reasoning thread}'', which is the overall reasoning logic that can be shared by a group of similar problems, and it is expected to be less sensitive to shallow, logic-unrelated perturbations such as scenarios, numbers and entities. At the same time, different reasoning threads can induce different principal directions, even when they solve the same set of questions.

We conduct a mathematical reasoning experiment to demonstrate the connection above. For each question sample, we first perturb its shallow semantics (scenarios, numbers and entities) and construct 10 questions that \textit{have different answers but can be solved with the same deduction process}. We also design two different reasoning templates that can both solve these 10 questions correctly. An example is shown in Table~\ref{tab:cotexample}. We construct three question groups from GSM8K~\citep{gsm8k}, and mix them with another 100 unrelated questions from the dataset. Finally, we apply principal component analysis (PCA) to the embeddings of all samples jointly, and visualize the reasoning subspaces of the selected question groups. To  compensate for possible bias introduced by dimensionality reduction, we also report the \textit{mean resultant length} (MRL)~\citep{mrl}, which measures how strongly the principal vectors concentrate around a certain direction in the original high-dimensional space.

\begin{table*}[t]
\centering
\caption{Example of a question group used in our empirical experiments.
\hl{Highlighted text} in the reasoning templates are variables that change with different questions.
See $\S$\ref{app:principal} for other groups.
}
\label{tab:cotexample}
\begin{threeparttable}
\begin{adjustbox}{width=\textwidth,center}
{\fontsize{6pt}{7pt}\selectfont
\begin{tabularx}{\linewidth}{>{\hsize=0.5\hsize}X>{\hsize=1.22\hsize}X>{\hsize=1.00\hsize}X>{\hsize=0.96\hsize}X>{\hsize=1.30\hsize}X}
\toprule[0.12em]
Description & Question \#1 & Question \#2 & Reasoning template 1 & Reasoning template 2 \\
\midrule
\Cell{
\textbf{Question group \#1} \\ \\
\textit{\textcolor{BrickRed}{Total sum} of the \textcolor{Cerulean}{first}, \textcolor{Melon}{second}, and \textcolor{Magenta}{last (0)} parts}
}
& \Cell{
\textit{``Billy sells CDs. He has 1,250 customers on Wednesday. \textcolor{Cerulean}{His first 500 customers buy 3 CDs each.} \textcolor{Melon}{His next 450 customers buy 8 CDs each.} \textcolor{Magenta}{His last 300 customers do not buy any CDs.} \textcolor{BrickRed}{How many CDs does Billy sell on Wednesday?}''\\
\textbf{Answer: 5100}}
}
& \Cell{
\textit{``At an arcade counter, \textcolor{Cerulean}{the first 125,000 kids win 8 tokens each.} \textcolor{Melon}{The next 175,000 kids win 3 tokens each.} \textcolor{Magenta}{The last 120,000 kids win none.} \textcolor{BrickRed}{How many tokens are handed out in total?}''\\
\textbf{Answer: 1525000}}
}
& \Cell{
\textit{``The first part contributes \hl{500} * \hl{3} = \hl{1,500}. The second part contributes \hl{450} * \hl{8} = \hl{3,600}. The remaining part contributes 0, so the total is \hl{1,500} + \hl{3,600} + 0 = \hl{5,100}.''}
}
& \Cell{
\textit{``If all \hl{1,250} cases contributed \hl{3} each, the total would be \hl{1,250} * \hl{3} = \hl{3,750}. The second group differs from that baseline by \hl{8} - \hl{3} per case, so the adjustment is \hl{450} * (\hl{8} - \hl{3}) = \hl{2,250}. The last group gives none, so remove \hl{300} * \hl{3} = \hl{900}, leaving \hl{3,750} + \hl{2,250} - \hl{900} = \hl{5,100}.''}
} \\
\bottomrule[0.12em]
\end{tabularx}
}
\end{adjustbox}
\end{threeparttable}
\end{table*}

\begin{figure}[t]
  \begin{center}
    \centerline{\includegraphics[width=\textwidth]{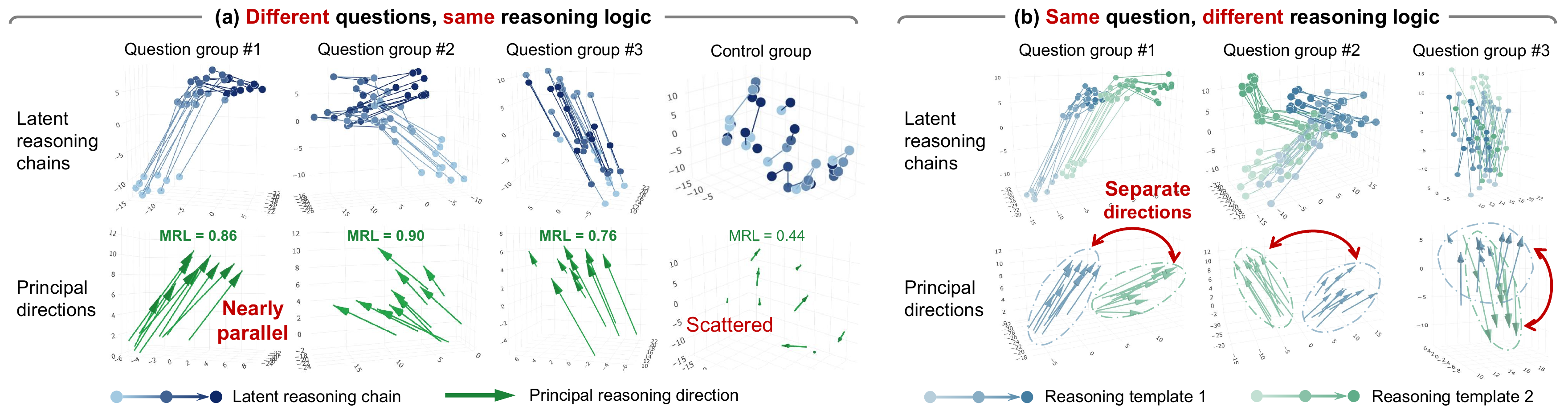}}
    \caption{
\begin{annG}Principal directions can reflect shared reasoning logic\end{annG}
(GSM8K samples; \smash{\raisebox{-1.5pt}{\includegraphics[scale=0.09]{figures/llama.png}}} Llama 3.1-8B-Instruct). \textbf{(a)} Latent chains and principal directions of question groups with different questions but the same reasoning template. The control group contains 10 random samples from 100 jointly-PCAed questions.  
\begin{annG}In question groups \#1--\#3, the principal directions (\textcolor[HTML]{1C8339}{green arrows}) form nearly parallel clusters with high mean resultant lengths (MRL), indicating a common direction within each group.\end{annG}
\textbf{(b)} \begin{annG}Comparison of two latent chain clusters with the same questions but different reasoning templates.\end{annG} 
Two principal-direction clusters point toward different directions whose angular separation varies across question groups. 
See $\S$\ref{app:principal} for more results.
}
    \label{fig:principal}
  \end{center}
  \vskip -0.35in
\end{figure}

Figure~\ref{fig:principal}(a) shows the latent chains and their principal directions under \textcolor[HTML]{447DA1}{reasoning template 1}. Within each question group, the principal directions are highly parallel, while the control group is scattered in the latent space. The MRL of each question group is also much higher than that of the control group, 
\begin{annG}showing that the principal vectors concentrate around a common direction. We thus suggest that \textbf{the direction can be connected with the reasoning logic shared within each group.}\end{annG}
Figure~\ref{fig:principal}(b) further adds the latent chains under \textcolor[HTML]{60AD89}{reasoning template 2}. Although the two sets of chains correspond to the same questions and answers, the two principal-direction clusters point toward different directions.
\begin{annG}Such separation reflects to the difference between the two reasoning logic, further supporting our suggestion above.\end{annG}

These results empirically connect the principal direction with \textit{logical form}, which we define here as the abstractable main reasoning logic shared across different instances. A classic example is Aristotle's syllogism: ``\textit{If $A$ is predicated of all $B$, and $B$ of all $C$, then $A$ must be predicated of all $C$}'', whose validity does not depend on the instantiation of $A$, $B$ and $C$. This connection bridges the geometry and logic of our conjecture, and gives the proposed geometric decomposition a more interpretable role in latent reasoning.

\subsection{The Orthogonal Subspace} \label{sec:orthogonal}

The orthogonal subspace $\mathcal{V}^{\perp}$ is the orthogonal complement of $\mathcal{V}^{\rightarrow}$.
While $\mathcal V^\rightarrow$ captures the core logical form of a latent chain, $\mathcal V^\perp$ can be viewed as carrying residual reasoning logic beyond it. It may include linguistic transitions between reasoning steps such as scenario grounding, strategy shifts and self-correction. 
Prior work suggests that such reflective ability is important for open-ended reasoning~\citep{reasonops,reasonexplore}. Despite not being included in the logical form, the semantic logic in the orthogonal subspace may also affect how the reasoning process unfolds.

To investigate which semantic logic contributes to the displacement in $\mathcal V^\perp$, we embed correct language CoTs generated by different models on MATH~\citep{math}, and measure the orthogonal displacement of each local reasoning step. Inspired by~\cite{structuredreason,reasonscaffold,reasonops}, we manually group sentence-level logical pivots into five types: 
\begin{itemize}[leftmargin=10pt,itemsep=1pt,topsep=2pt]
\item \textbf{Clarification}: steps that restate the goal or ground the current condition in the problem statement, including sentences with ``\textit{I need to}'', ``\textit{the question is}'', and ``\textit{looking at}''.
\item \textbf{Inference}: steps that derive a new intermediate consequence or carry out calculation, including sentences with ``\textit{now}'', ``\textit{let me calculate}'', ``\textit{so we have}'', and ``\textit{this means}''.
\item \textbf{Transition}: steps that redirect the reasoning path, including sentences with ``\textit{but}'' and ``\textit{however}''.
\item \textbf{Verification}: steps that check, verify, or correct a previous derivation, including sentences with ``\textit{check}'', ``\textit{double-check}'', ``\textit{verify}'', and ``\textit{make sure}''.
\item \textbf{Conclusion}: the final steps that produce the answer, \textit{e.g.}, ``\textit{I think that's it}'', ``\textit{the answer should be}'', and ``\textit{now produce final answer}''.
\end{itemize}

\begin{figure}[t]
  \begin{center}
\centerline{\includegraphics[width=0.98\textwidth]{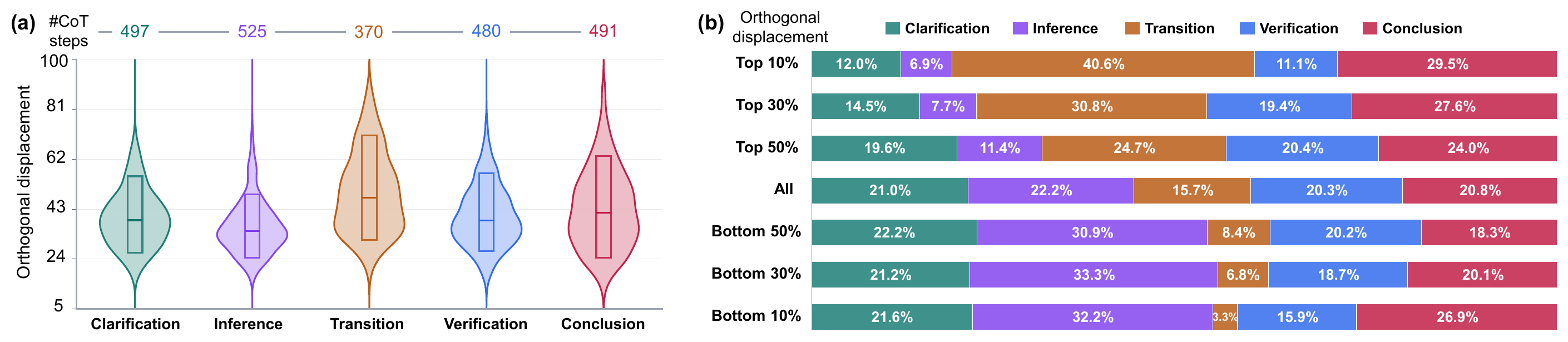}}
    \caption{\begin{annG}Different semantic logic types have different orthogonal displacement\end{annG} (MATH; \smash{\raisebox{-1.5pt}{\includegraphics[scale=0.09]{figures/llama.png}}} Llama 3.1-8B-Instruct). \textbf{(a)} Distribution of orthogonal displacement grouped by logical pivots. 
    \begin{annG}Transitions have the highest median,  and inferences cluster at lower values.\end{annG}
    \textbf{(b)} \begin{annG}A closer look:\end{annG} proportion of pivots among reasoning steps with different levels of orthogonal displacement. 
    \begin{annG}From the top 10\% to the bottom 10\%, transition pivots decrease from 40.6\% to 3.3\%, while inference pivots increase from 6.9\% to 32.2\%. 
    This indicates that semantic transitions play a more important role in the orthogonal subspace than inferences.
    \end{annG} See $\S$\ref{app:orthogonal} for more results.}
    \label{fig:orthogonal}
  \end{center}
  \vskip -0.35in
\end{figure}

Figure~\ref{fig:orthogonal} reports the statistical results. It indicates that different semantic logic types show different magnitudes of displacement in $\mathcal V^\perp$. An obvious example is that \textbf{transition}, which often redirects to another reasoning branch, has the strongest orthogonal displacement; while \textbf{inference}, which is more tightly tied to the logical form, has the weakest displacement. This suggests \textbf{a positive association between the orthogonal subspace and semantic transitions in reasoning}. 
Although it is hard to assign each logic type to a specific orthogonal direction, 
this result indicates that orthogonal exploration in latent chains should not be overlooked for complex reasoning. 
 
\section{Geometric Decomposition as Latent Supervision} \label{sec:gdlatent}

To show the practical value of geometric decomposition in latent reasoning training, we adapt it to the self-distillation-based latent SFT framework~\citep{codi,simcot} to make it more informative and geometrically interpretable.

\subsection{Outcome-rewarding Latent SFT} \label{sec:orm}

Traditional latent SFT trains the model by the language modeling loss on the final answer, with the latent states inserted into the forward pass before answer decoding. Given a question $x$ and ground-truth answer tokens $a=(a_1,\ldots,a_T)$, Latent-LM loss is formalized as \vspace{-0.5em}
\begin{equation} \label{eq:latentlm}
\mathcal L_{\mathrm{Latent\text{-}LM}}(x,\mathcal{Z},a;\Theta):=-\frac1T\sum_{t=1}^{T}\log p_\Theta(a_t\mid x,\mathcal Z,a_{<t})  \vspace{-0.3em}
\end{equation}
For a self-distillation framework, the ground-truth language CoT gives a teacher latent chain $\mathcal Z_t=(z_{t,1},\ldots,z_{t,K_t})$ and the latent CoT gives a student latent chain $\mathcal Z_s=(z_{s,1},\ldots,z_{s,K_s})$. The same model is co-trained with both textual language modeling and the Latent-LM loss $\mathcal L_{\mathrm{Latent\text{-}LM}}(x,\mathcal{Z}_s,a;\Theta)$. 
CODI~\citep{codi} further uses an answer distillation loss $\mathcal L_{\mathrm{answer\text{-}distill}}:=\frac1L\sum_{l=1}^{L}\Vert\operatorname{stopgrad}(z_t^{(l)})-z_s^{(l)}\Vert^2$ to strengthen the teacher-student alignment in the latent answer space.

Unlike LM in language CoT, only the answer tokens are aligned in $\mathcal L_{\mathrm{Latent\text{-}LM}}$. These objectives mainly supervise whether the latent chain reaches an answer state for better decoded outcomes, 
but \textit{give little guidance on the latent reasoning process}. 
As a result, the model struggles to understand the reasoning space, which may end up taking the easy way out: \textbf{intermediate reasoning states crowd near an exit that leads to the answer space}.

We first theoretically show that any differentiable, convex outcome-based latent SFT objective pushes intermediate latent states toward an ``ideal exit''. The latent chain converges near this point, which geometrically appears as a crowding of intermediate states around the exit.

\begin{theorem}[Training-time convergence of latent chain] \label{thm:convergence}
Assume for every sample $x$, there exists a unique ideal $\texttt{<CoT-Exit>}$ state $\texttt{e}:=\arg\min_z\mathcal L(z)$ with $\nabla_z\mathcal L(\texttt{e})=0$. That is, the training loss $\mathcal L(z)$ tends to make the latent chain $\mathcal Z=(z_i)_{i=1}^{K}$, $K\ge2$ end at $\texttt{e}$ before entering the answer space. If $\mathcal L(z)$ is differentiable and convex over each latent state $z\in\mathbb R^d$, and its gradient is $L_g$-Lipschitz continuous for any $z_i,z_j\in\mathcal Z\cup\{\texttt{e}\}$, namely $\Vert\nabla_z\mathcal L(z_i)-\nabla_z\mathcal L(z_j)\Vert\le L_g\Vert z_i-z_j\Vert$, then, under a first-order linear approximation to the Transformer architecture:

(1) For any $z_k\ne\texttt{e}$, $k=2,\ldots,K$ we have \vspace{-0.5em}
\begin{equation}
\Vert z_k^{(t+1)}-\texttt{e}\Vert^2\le \Vert z_k^{(t)}-\texttt{e}\Vert^2-\underbrace{\eta\left(\frac{2}{L_g}-\eta\right)\Vert\nabla_z\mathcal L(z_k^{(t)})\Vert^2}_{\ge0}
\vspace{-1.7em}
\end{equation}
where the learning rate $0<\eta<2/L_g$. 

(2) The $\ell_2$ distance from each state $z_k, k \ne 1$ to $\texttt{e}$ converges to zero as training steps increase.
\end{theorem}

See $\S$\ref{app:convergenceproof} for the proof. Note that we do not include the $\texttt{<CoT-Entrance>}$ state $z_1$ in the statements since $z_1$ is mainly determined by the question rather than the reasoning process. Under the condition in Theorem~\ref{thm:convergence}, both Latent-LM and answer distillation losses push latent states toward $\texttt{e}$. This exit does not necessarily map to the correct answer anchor; see $\S$\ref{app:anchor} for more analyses of this issue. 

\begin{figure}[t]
  \begin{center}
    \centerline{\includegraphics[width=0.98\textwidth]{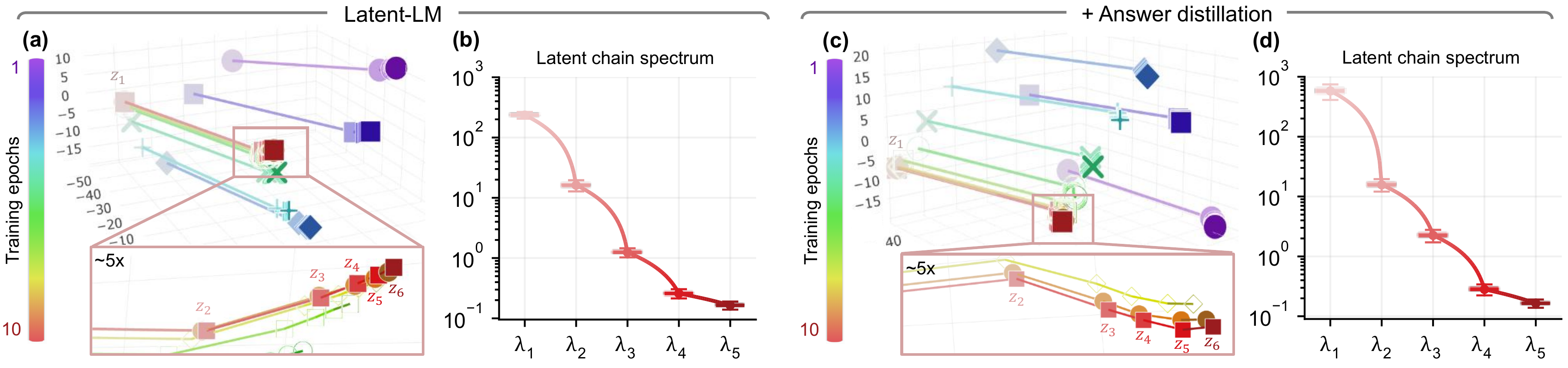}}
    \caption{
Convergence of latent chains in outcome-rewarding models: 
\begin{annG}Latent-LM and Latent-LM + answer distillation\end{annG}
(MATH; \smash{\raisebox{-1.5pt}{\includegraphics[scale=0.09]{figures/llama.png}}} Llama 3.2-1B-Instruct). \textbf{(a)(c)} Latent chains at different training epochs. 
\begin{annG} Insets show magnified views at the final epoch:\end{annG}
intermediate states $z_2$--$z_5$ crowd around the exit $z_6$.
\begin{annG}This convergence is also visible in early SFT (purple chain) despite not being observed in the pretrained checkpoints.\end{annG}
\textbf{(b)(d)} Spectrum of the latent chain. For both Latent-LM with or without answer distillation, \begin{annR}the spectral masses are dominated by $\lambda_1$ while $\lambda_2$--$\lambda_5$ are strongly suppressed.\end{annR} }
    \label{fig:orm}
  \end{center}
  \vskip -0.35in
\end{figure}

We capture the latent state trajectories of models fine-tuned by (1) Latent-LM and (2) Latent-LM + answer distillation for fixed training steps in Figure~\ref{fig:orm}. They indicate that, except for $\texttt{<CoT-Entrance>}$, the latent states crowd inside a very small neighborhood.

\paragraph{Spectral collapse.}
The convergence of the latent chain indicates a collapsed reasoning space. It has large spectral mass along the entrance-to-exit direction, while the masses in the orthogonal directions are strongly suppressed. The theorem below quantifies the extremely long-tailed orthogonal spectrum.

\begin{theorem}[Collapse of the orthogonal subspace] \label{thm:spectrum}
Let $\mathcal Z$ be a latent chain that converges to the ideal $\texttt{<CoT-Exit>}$ state $\texttt{e}$, with $\Vert z_k-\texttt{e}\Vert\le\varepsilon$ for $k=2,\ldots,K$ where $0\le\varepsilon<\Vert z_1-\texttt{e}\Vert$. Denote the average state by $\bar z:=\frac1K\sum_{k=1}^{K}z_k$, the covariance matrix by $\operatorname{Cov}(\mathbf Z):=\frac1K\sum_{k=1}^{K}(z_k-\bar z)(z_k-\bar z)^\top$, and its eigenvalues by $\lambda_1\ge\lambda_2\ge\cdots\ge0$. Then we have 
\begin{equation}
\sum_{i\ge2}\lambda_i\le \frac{K\varepsilon^2}{\left(\Vert z_1-\texttt{e}\Vert-\varepsilon\right)^2}\lambda_1  \vspace{-0.5em}
\end{equation} 
\end{theorem}

See $\S$\ref{app:spectrumproof} for the proof. 
Figure~\ref{fig:orm} shows the spectrum of outcome-rewarding latent reasoning: \begin{annR} the spectral masses are dominated by $\lambda_1$ while the remaining eigenvalues $\lambda_2$--$\lambda_5$ are strongly suppressed. \end{annR}
Geometrically, the chain is almost straightened, implying that the model tries to jump to a conclusion from the first latent step, instead of a step-by-step reasoning. 
This could harm the expressivity of reasoning models especially on difficult problems.

\subsection{Geometric Decomposition for Latent SFT}  \label{sec:gdloss}

To tackle the issues in outcome-rewarding SFT, we utilize geometric decomposition for a more geometrically interpretable self-distillation objective. We first discuss the two aims of the proposed method, and then show how they are naturally combined into a single spectral objective.

\textbf{1st aim: principal direction alignment}.
This aim \textbf{aligns the student's exploration strength on the teacher's principal direction}. 
\begin{annG}Specifically, it matches the student's spectral mass along teacher's principal direction to that of the teacher itself. 
The purpose is twofold. (1) It encourages the student latent states toward the direction associated with the main reasoning thread. (2) Rather than forcing the student's principal direction to match the teacher's, aligning principal spectral masses leaves room for student's exploration in orthogonal directions, which will be explained in the 2nd aim.\end{annG}

We first compute the centralized compact SVD as $\mathbf Z_t-\mathbf{1}_{K_t}\bar z_t^\top=\mathbf U_t\boldsymbol{\Sigma}_t\mathbf V_t^\top$ and $\mathbf Z_s-\mathbf{1}_{K_s}\bar z_s^\top=\mathbf U_s\boldsymbol{\Sigma}_s\mathbf V_s^\top$. Then, the teacher's \textit{principal spectral mass} is defined as: 
\begin{equation}
m_t^{\rightarrow}:=\frac{\lambda_{t,1}}{\operatorname{tr}(\boldsymbol{\Sigma}_t^2)/K_t+\varepsilon_1}
\end{equation}
where $\lambda_{t,1}$ is the largest eigenvalue of teacher covariance and $\varepsilon_1$ is a small constant in case of very short CoT samples. Denote by $\lambda_{s,t}^{\rightarrow}:=v_{t,1}^\top\frac{\mathbf V_s\boldsymbol{\Sigma}_s^2\mathbf V_s^\top}{K_s}v_{t,1}$ the eigenvalue of the student covariance projected to the teacher's principal direction. Then, the \textit{effective principal spectral mass} of $\mathcal Z_s$ projected to $\mathcal Z_t$ is
\begin{equation}
m_{s\to t}^{\rightarrow}:=\frac{\lambda_{s,t}^{\rightarrow}}{\operatorname{tr}(\boldsymbol{\Sigma}_s^2)/K_s+\varepsilon_1}
\end{equation}
And the alignment loss is defined between the two spectral masses: 
\begin{equation} \label{eq:principal}
\mathcal L^{\rightarrow}:=m_t^{\rightarrow}\log\frac{m_t^{\rightarrow}}{m_{s\to t}^{\rightarrow}}\equiv -m_t^{\rightarrow}\log m_{s\to t}^{\rightarrow} 
\end{equation}
where the equivalent form drops the teacher-only term $m_t^{\rightarrow}\log m_t^{\rightarrow}$ as teacher gradients are stopped.

\textbf{2nd aim: orthogonal subspace uniformization} (for $r \ge 2$ samples only).
Unlike the 1st aim, we do not align the student's orthogonal subspace to the teacher's as its orthogonal masses are less stable and may introduce noise. Instead, we \textbf{uniformly expand the student chain over the effective dimensions in the teacher's orthogonal subspace}. 
\begin{annG}Specifically, we use the same form as the alignment loss but align the student's orthogonal spectral masses with a uniform target. This encourages the student chain to explore more dimensions and counteracts spectral collapse. 

We first define the \textit{target spectral masses} by distributing the remaining masses equally over the $r-1$ effective dimensions:\end{annG} 
\begin{equation} 
m_{t,1}^{\perp}=m_{t,2}^{\perp}=\cdots=m_{t,r-1}^{\perp}:=\frac{1-m_t^{\rightarrow}}{r-1}
\end{equation} 
and define the student's \textit{effective orthogonal spectral masses} $m_{s\to t,i}^{\perp}$ as the eigenvalues $\lambda_{s\to t,1}^{\perp},\ldots,\lambda_{s\to t,r-1}^{\perp}$ of the student covariance projected to the teacher's orthogonal subspace $(\mathbf I-v_{t,1}v_{t,1}^\top)\frac{\mathbf V_s\boldsymbol{\Sigma}_s^2\mathbf V_s^\top}{K_s}(\mathbf I-v_{t,1}v_{t,1}^\top)$, that is,  \vspace{-1em}
\begin{equation} 
m_{s\to t,i}^{\perp}:=\frac{\lambda_{s\to t,i}^{\perp}}{\operatorname{tr}(\boldsymbol{\Sigma}_s^2)/K_s+\varepsilon_1}  + \varepsilon_2 
\end{equation}
where $\varepsilon_2$ is a small constant in case of zero $\lambda_{s\to t,i}^{\perp}$. Thus, the orthogonal uniformization loss is
\begin{equation}  \label{eq:orthogonal}
\mathcal L^{\perp}:=\smash{\sum_{i=1}^{r-1}m_{t,i}^{\perp}}\log\frac{m_{t,i}^{\perp}}{m_{s\to t,i}^{\perp}}\equiv -\smash{\sum_{i=1}^{r-1}m_{t,i}^{\perp}}\log m_{s\to t,i}^{\perp}
\end{equation} 

\paragraph{Overall geometric decomposition objective.}
We normalize the spectral masses to form two probability distributions in the effective dimensions of the teacher space:
\begin{equation}
q_t:=[m_t^{\rightarrow},m_{t,1}^{\perp},\ldots,m_{t,r-1}^{\perp}],\quad
q_s:=[m_{s\to t}^{\rightarrow},m_{s\to t,1}^{\perp},\ldots,m_{s\to t,r-1}^{\perp}]
\end{equation} 
We then combine the two aims into a simple Kullback--Leibler (KL) distribution matching objective: 
\begin{equation}  \label{eq:gdkl}
\mathcal L_{\mathrm{GD}}:=\mathcal L^{\rightarrow}+\mathcal L^{\perp}
=m_t^{\rightarrow}\log\frac{m_t^{\rightarrow}}{m_{s\to t}^{\rightarrow}}
+\sum_{i=1}^{r-1}m_{t,i}^{\perp}\log\frac{m_{t,i}^{\perp}}{m_{s\to t,i}^{\perp}}
\equiv \underline{D_{\operatorname{KL}}(q_t\Vert q_s)} 
\end{equation}
This form follows the standard KL-based distillation~\citep{kd}, so it can be directly used as a geometry-aware auxiliary loss without introducing new architectures. 

\begin{annG}
\paragraph{SFT procedure.} 
During latent SFT, we use $\mathcal L_{\mathrm{GD}}$ as an auxiliary loss for Latent-LM, replacing outcome-rewarding distillation losses such as answer distillation. The total loss is
\begin{equation}  \label{eq:totalloss}
\mathcal L = \mathcal L_{\mathrm{LM}} + \alpha \mathcal L_{\mathrm{Latent\text{-}LM}} + \beta \mathcal L_{\mathrm{GD}}
\end{equation}
where $\mathcal L_{\mathrm{LM}}$ is the teacher's causal language modeling loss over both the CoT and the answer tokens, $\mathcal L_{\mathrm{Latent\text{-}LM}}$ is the student loss over answer tokens only, and $\mathcal L_{\mathrm{GD}}$ distills the teacher-chain geometry to the student. $\alpha$ and $\beta$ are coefficients of the two student objectives. 

Training proceeds in five steps. (1) We process each question with its ground-truth CoT and answer to compute $\mathcal L_{\mathrm{LM}}$ and extract the teacher chain. (2) Starting from the question, the student performs $K$ latent reasoning steps. At each intermediate step, a learnable projector maps the latent state to the next input, without decoding into text. (3) The student decodes the answer and computes $\mathcal L_{\mathrm{Latent\text{-}LM}}$. (4) Compact SVD is applied to the centered teacher and student chains for $\mathcal L_{\mathrm{GD}}$. (5) Losses are weighted and backpropagated. Gradients from $\mathcal L_{\mathrm{Latent\text{-}LM}}$ and $\mathcal L_{\mathrm{GD}}$ propagate through all $K$ latent steps, accumulating their contributions to the shared parameters as in backpropagation through time \citep{bptt}.
\end{annG}

\paragraph{Advantages, geometrically and informationally.}
Through $\mathcal L_{\mathrm{GD}}$ we inject global, geometric reasoning information into Latent SFT. 
\textit{First}, \textbf{orthogonal uniformization greatly alleviates the convergence of the reasoning chain and the spectral collapse} in outcome-rewarding methods. 
Intermediate reasoning states now have a much greater impact on searching for the correct exit. \textit{Second}, \textbf{the principal direction alignment prevents reasoning from drifting away from the logical form.} This gives a geometry-aware process-rewarding supervision: compared with step-level supervision, it is less sensitive to noise in reasoning steps and gives more freedom to latent reasoning. 

We also provide an information-theoretic view for the advantage of $\mathcal L_{\mathrm{GD}}$. For outcome-rewarding methods, the answer anchor receives inadequate information about the reasoning space as the latent states carry almost only one dimension of it. Conversely, $\boldsymbol{\mathcal L_{\mathrm{GD}}}$\textbf{ expands the orthogonal directions which enrich the information carried by the chain}. To formalize, we introduce the \textit{coding rate}~\citep{mcr2} in information theory, which estimates the average number of bits needed to encode finite samples up to a distortion level $\epsilon$. The following theorem shows that a uniform orthogonal spectrum maximizes the coding rate.

\begin{theorem}[Uniform orthogonal spectrum maximizes coding rate] \label{thm:codingrate}
Define the coding rate of $\mathcal Z$ as 
\begin{equation}
R(\mathcal Z,\epsilon):=\frac12\log\det\left(\mathbf I_r+\frac d{K\epsilon^2}\boldsymbol{\Sigma}^2\right) 
\end{equation}
where the distortion $\epsilon>0$. When the total spectral mass $\operatorname{tr}(\boldsymbol{\Sigma}^2)/K$ and the principal spectral mass $m^\rightarrow=\frac{\lambda_1}{\operatorname{tr}(\boldsymbol{\Sigma}^2)/K}$ are fixed, $R(\mathcal Z,\epsilon)$ is maximized if $\lambda_2=\cdots=\lambda_r$.
\end{theorem}

See $\S$\ref{app:codingrateproof} for the proof. 
This indicates that $\mathcal L_{\mathrm{GD}}$ makes the latent chain carry more information about the reasoning space by expanding the dimensions; it explains how our approach guides the model to perform latent reasoning in a more interpretable way.

\section{Experiments} \label{sec:experiments}

\begin{table*}[t]
\centering
\caption{Main results. \begin{annB}``Latent-LM'' refers to the self-distillation-based latent reasoning model with textual LM loss for the teacher and Latent-LM loss \eqref{eq:latentlm} for the student.\end{annB} Best latent reasoning results are in \textbf{bold}. 
See $\S$\ref{app:gsm8k} for more results.
}
\vspace{-0.3em}
\label{tab:main}
\begin{threeparttable}
\setlength{\tabcolsep}{2.8pt}
\begin{adjustbox}{width=\textwidth,center}
\begin{tabular}{lrcrrcrrcr}
\toprule[0.12em]
& \multicolumn{3}{c}{MATH} & \multicolumn{3}{c}{NuminaMath-CoT (10\%)} & \multicolumn{3}{c}{CommonsenseQA-CoT} \\
 & \multicolumn{1}{c}{Pass@1$\uparrow$} & Avg. \#\{T\}$\downarrow$ & EFF$\uparrow$ & \multicolumn{1}{c}{Pass@1$\uparrow$} & Avg. \#\{T\}$\downarrow$ & EFF$\uparrow$ & \multicolumn{1}{c}{Pass@1$\uparrow$} & Avg. \#\{T\}$\downarrow$ & EFF$\uparrow$ \\
\midrule

\rowcolor{gray!0.9} \multicolumn{10}{c}{\smash{\raisebox{-1.5pt}{\includegraphics[scale=0.09]{figures/llama.png}}} \texttt{Llama 3.2-1B-Instruct}} \\
CoT-SFT & \begin{annB}$12.18$\end{annB} & \begin{annB}$231.6$\end{annB} & \begin{annB}$0.05$\end{annB} & \begin{annB}$6.41$\end{annB} & \begin{annB}$130.8$\end{annB} & \begin{annB}$0.05$\end{annB} & $68.06$ & $41.9$ & $1.62$ \\
\midrule
Latent-LM & $8.30$ & $6$ & $1.38$ & $12.82$ & $6$ & $2.14$ & $67.73$ & $6$ & $11.29$ \\
\quad + answer distill \citep{codi} & $8.02$ & $6$ & $1.34$ & $12.82$ & $6$ & $2.14$ & $67.16$ & $6$ & $11.19$ \\
\quad + answer distill + step decode \citep{simcot} & $7.58$ & $6$ & $1.26$ & $11.54$ & $6$ & $1.92$ & $67.49$ & $6$ & $11.25$ \\

\rowcolor{SkyBlue!15}
\quad + principal $\mathcal{L}^{\rightarrow}$ \eqref{eq:principal} & $9.62$ & $6$ & $1.60$ & $\mathbf{14.10}$ & $6$ & $\mathbf{2.35}$ & $66.83$ & $6$ & $11.14$ \\
\rowcolor{SkyBlue!15}
\quad + orthogonal $\mathcal{L}^{\perp}$ \eqref{eq:orthogonal} & $9.10$ & $6$ & $1.52$ & $12.82$ & $6$ & $2.14$ & $72.07$ & $6$ & $12.01$ \\
\rowcolor{SkyBlue!30}
\quad  + $\mathcal{L}_{\mathrm{GD}}$ \eqref{eq:gdkl} & $\mathbf{9.74}$ & $6$ & $\mathbf{1.62}$ & $\mathbf{14.10}$ & $6$ & $\mathbf{2.35}$ & $\mathbf{73.14}$ & $6$ & $\mathbf{12.19}$ \\
\midrule\midrule
\rowcolor{gray!0.9} \multicolumn{10}{c}{\smash{\raisebox{-1.5pt}{\includegraphics[scale=0.09]{figures/llama.png}}} \texttt{Llama 3.1-8B-Instruct}} \\
CoT-SFT & \begin{annB}$36.04$\end{annB} & \begin{annB}$498.1$\end{annB} & \begin{annB}$0.07$\end{annB} & \begin{annB}$19.23$\end{annB} & \begin{annB}$565.2$\end{annB} & \begin{annB}$0.03$\end{annB} & $52.25$ & $53.2$ & $0.98$ \\
\midrule
Latent-LM & $11.54$ & $6$ & $1.92$ & $14.10$ & $6$ & $2.35$ & $71.66$ & $6$ & $11.94$ \\
\quad + answer distill \citep{codi} & $6.40$ & $6$ & $1.07$ & $12.82$ & $6$ & $2.14$ & $\mathbf{83.87}$ & $6$ & $\mathbf{13.98}$ \\
\quad + answer distill + step decode \citep{simcot} & $5.68$ & $6$ & $0.95$ & $12.82$ & $6$ & $2.14$ & $81.16$ & $6$ & $13.53$ \\
\rowcolor{SkyBlue!15}
\quad + principal $\mathcal{L}^{\rightarrow}$ \eqref{eq:principal} & $9.54$ & $6$ & $1.59$ & $15.38$ & $6$ & $2.56$ & $71.83$ & $6$ & $11.97$ \\
\rowcolor{SkyBlue!15}
\quad + orthogonal $\mathcal{L}^{\perp}$ \eqref{eq:orthogonal} & $10.36$ & $6$ & $1.73$ & $\mathbf{19.23}$ & $6$ & $\mathbf{3.21}$ & $71.74$ & $6$ & $11.96$ \\
\rowcolor{SkyBlue!30}
\quad + $\mathcal{L}_{\mathrm{GD}}$ \eqref{eq:gdkl} & $\mathbf{12.92}$ & $6$ & $\mathbf{2.15}$ & $\mathbf{19.23}$ & $6$ & $\mathbf{3.21}$ & $82.31$ & $6$ & $13.72$ \\

\midrule\midrule
\rowcolor{gray!0.9} \multicolumn{10}{c}{\smash{\raisebox{-4pt}{\includegraphics[scale=0.08]{figures/qwen.png}}}\texttt{Qwen 3-0.6B}} \\
CoT-SFT & \begin{annB}$19.66$\end{annB} & \begin{annB}$287.3$\end{annB} & \begin{annB}$0.07$\end{annB} & \begin{annB}$25.64$\end{annB} &\begin{annB}$345.3$\end{annB} & \begin{annB}$0.07$\end{annB} & $64.37$ & $58.8$ & $1.09$ \\
\midrule
Latent-LM & $9.72$ & $6$ & $1.62$ & $16.67$ & $6$ & $2.78$ & $61.75$ & $6$ & $10.29$ \\
\quad + answer distill \citep{codi} & $10.12$ & $6$ & $1.69$ & $19.23$ & $6$ & $3.21$ & $59.62$ & $6$ & $9.94$ \\
\rowcolor{SkyBlue!15}
\quad + principal $\mathcal{L}^{\rightarrow}$ \eqref{eq:principal} & $11.18$ & $6$ & $1.86$ & $19.23$ & $6$ & $3.21$ & $61.75$ & $6$ & $10.29$ \\
\rowcolor{SkyBlue!15}
\quad + orthogonal $\mathcal{L}^{\perp}$ \eqref{eq:orthogonal} & $11.30$ & $6$ & $1.88$ & $15.38$ & $6$ & $2.56$ & $62.49$ & $6$ & $10.42$ \\
\rowcolor{SkyBlue!30}
\quad + $\mathcal{L}_{\mathrm{GD}}$ \eqref{eq:gdkl} & $\mathbf{11.62}$ & $6$ & $\mathbf{1.94}$ & $\mathbf{20.51}$ & $6$ & $\mathbf{3.42}$ & $\mathbf{63.64}$ & $6$ & $\mathbf{10.61}$ \\

\midrule\midrule
\rowcolor{gray!0.9} \multicolumn{10}{c}{\smash{\raisebox{-4pt}{\includegraphics[scale=0.08]{figures/qwen.png}}}\texttt{Qwen 3-8B}} \\

CoT-SFT & \begin{annB}$54.10$\end{annB} & \begin{annB}$398.1$\end{annB} & \begin{annB}$0.14$\end{annB} & \begin{annB}$33.33$\end{annB} & \begin{annB}$442.5$\end{annB} & \begin{annB}$0.08$\end{annB} & $80.92$ & $55.9$ & $1.45$ \\
\midrule
Latent-LM & $27.06$ & $6$ & $4.51$ & $29.49$ & $6$ & $4.92$ & $80.34$ & $6$ & $13.39$ \\
\quad + answer distill \citep{codi} & $26.64$ & $6$ & $4.44$ & $28.21$ & $6$ & $4.70$ & $77.81$ & $6$ & $12.97$ \\
\rowcolor{SkyBlue!15}
\quad + principal $\mathcal{L}^{\rightarrow}$ \eqref{eq:principal} & $20.02$ & $6$ & $3.34$ & $28.21$ & $6$ & $4.70$ & $80.84$ & $6$ & $13.47$ \\
\rowcolor{SkyBlue!15}
\quad + orthogonal $\mathcal{L}^{\perp}$ \eqref{eq:orthogonal} & $22.04$ & $6$ & $3.67$ & $26.92$ & $6$ & $4.49$ & $80.34$ & $6$ & $13.39$ \\
\rowcolor{SkyBlue!30}
\quad + $\mathcal{L}_{\mathrm{GD}}$ \eqref{eq:gdkl} & $\mathbf{27.62}$ & $6$ & $\mathbf{4.60}$ & $\mathbf{34.62}$ & $6$ & $\mathbf{5.77}$ & $\mathbf{81.24}$ & $6$ & $\mathbf{13.54}$ \\

\bottomrule[0.12em]
\end{tabular}
\end{adjustbox}
\end{threeparttable}
\vspace{-1em}
\end{table*} 

\paragraph{Setup.} 
We mainly use MATH~\citep{math} and the first 10\% subset of NuminaMath-CoT~\citep{numinamath} for mathematical reasoning SFT. Both datasets contain more than $10\times$ longer language CoTs compared with GSM8K. We also evaluate CommonsenseQA~\citep{commonsenseqa} with ground-truth CoT provided by~\cite{codi} for non-mathematical scenarios. 

We evaluate our geometric decomposition-based objective under the self-distillation framework from CODI~\citep{codi} and SIM-CoT~\citep{simcot}. We follow their configurations unless otherwise stated, including 6 fixed latent states, LoRA fine-tuning~\citep{lora}, the colon token in ``\textit{The answer is\textbf{:}}'' as the answer anchor, and a two-layer MLP projector with layer normalization that maps each output latent state to the next latent input. During post-training, we exclude the last step of the teacher chain from geometric supervision because it is usually closer to the answer space than the reasoning space. More detailed setup and hyperparameters are given in $\S$\ref{app:setup}.

\paragraph{Comparative results.}
We compare our method with language CoT fine-tuning (CoT-SFT),  outcome-rewarding Latent-LM, answer distillation from CODI~\citep{codi}, and the process-rewarding step decoding method from SIM-CoT~\citep{simcot}. We also evaluate the two aims of our objective, principal direction alignment $\mathcal L^{\rightarrow}$ and orthogonal subspace uniformization $\mathcal L^{\perp}$, separately. Table~\ref{tab:main} reports Pass@1, average number of reasoning tokens $\#\{T\}$, and token efficiency~\citep{draftthinking} $\mathrm{EFF}:=\mathrm{Pass@1}/\#\{T\}$ for CoT compression effectiveness. We observe the following: 

(1) \textbf{Latent SFT with $\mathcal L_{\mathrm{GD}}$ consistently outperforms outcome-rewarding methods \iffalse and step decoding \fi on mathematical reasoning.} $\mathcal L_{\mathrm{GD}}$ improves over Latent-LM and CODI's answer distillation by relatively $12.7\%/35.5\%$ on MATH and $21.7\%/22.3\%$ on NuminaMath-CoT on average. 
On CommonsenseQA, our method reaches the best performance for 3 out of 4 models, suggesting that its geometric advantage is not limited to mathematical reasoning. \begin{annP} \end{annP}

(2) \begin{annB}\textbf{All latent reasoning models show strong reasoning token efficiency}. CoT-SFT often requires hundreds of reasoning tokens for better performance, which leads to much lower token efficiency. 
In contrast, latent reasoning models significantly surpass CoT-SFT in token efficiency, suggesting much more efficient inference and a lower token cost. Although latent reasoning with $\mathcal L_{\mathrm{GD}}$ still underperform explicit CoT, it reaches the best token efficiency among all baselines and closes the performace gap between latent reasoning and explicit CoT.\end{annB}

(3) \textbf{Two aims are better than one.} Only using $\mathcal L^{\rightarrow}$ may leave latent chain convergence unaddressed, and only using $\mathcal L^{\perp}$ may not provide a stable reasoning progress. As a result, neither separate component gives consistent improvements like $\mathcal{L}_{\mathrm{GD}}$ does. 

\begin{figure}[t]
  \begin{center}
    \centerline{\includegraphics[width=0.98\textwidth]{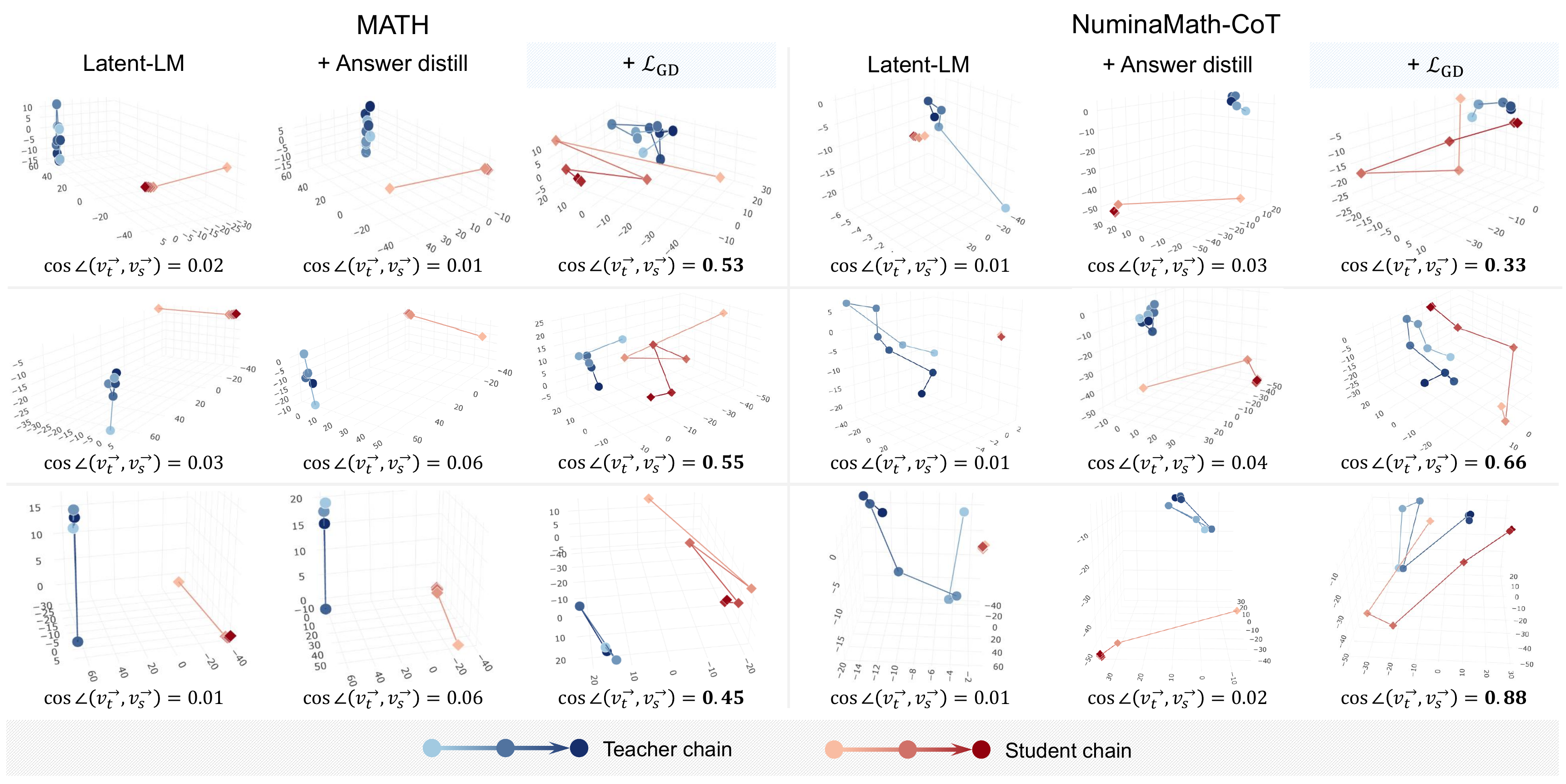}}
    \caption{
Visualization of latent reasoning spaces (MATH and NuminaMath-CoT; \smash{\raisebox{-1.5pt}{\includegraphics[scale=0.09]{figures/llama.png}}} Llama 3.2-1B-Instruct). $\cos \angle(v_t^{\rightarrow}, v_s^{\rightarrow})$ denotes the absolute cosine similarity between the teacher and student principal directions. 
Compared to answer distillation as an auxiliary, $\mathcal{L}_{\mathrm{GD}}$ exhibits a much higher principal direction similarity and more diverse chain geometry.  
See $\S$\ref{app:visual} for more results.
    }
    \label{fig:chaincomp}
  \end{center}
  \vskip -0.3in
\end{figure}

\begin{wrapfigure}[14]{r}{0.25\textwidth}
\centering
\vspace{-0.5in}
\includegraphics[width=0.25\textwidth]{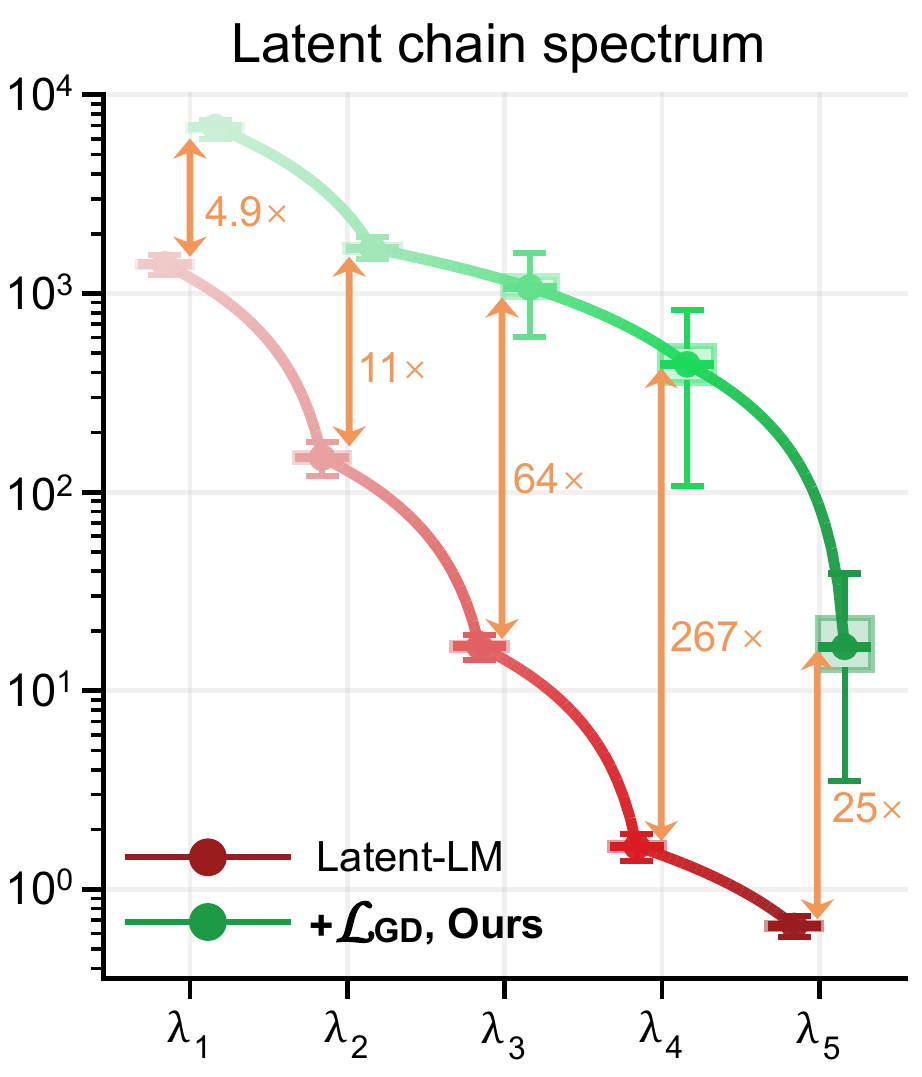}

\captionof{figure}{Comparison of the latent chain spectrum (MATH; \smash{\raisebox{-1.5pt}{\includegraphics[scale=0.09]{figures/llama.png}}} Llama 3.1-8B-Instruct). }
    \label{fig:spectrumcomp}
\end{wrapfigure}

\subsection{Visualization of the Latent Reasoning Space} \label{sec:visual}

To further inspect the reasoning geometry, we apply PCA to the teacher and student chains jointly and visualize them. Some examples are shown in Figure~\ref{fig:chaincomp}. We also report the absolute cosine similarity between the teacher and student principal directions. Latent-LM and answer distillation both show a clear convergence pattern: the latent states collapse into an almost straight line which is nearly orthogonal to the teacher principal direction. Instead, $\mathcal L_{\mathrm{GD}}$ produces latent chains with richer orthogonal structure, as well as making the student principal direction more aligned with the teacher. 
Figure~\ref{fig:spectrumcomp} further compares the overall spectrum of latent chains. With orthogonal subspace uniformization, $\mathcal L_{\mathrm{GD}}$ gives up to $267\times$ stronger spectral mass in the orthogonal directions than Latent-LM, greatly alleviating spectral collapse. These geometric effects are important reasons for $\mathcal L_{\mathrm{GD}}$'s effectiveness.
\vspace{-0.5em}
\paragraph{See $\S$\ref{app:experiment} for more experiment results.}
\vspace{-0.5em}

\section{Conclusion}
\vspace{-0.6em}

We revisit latent reasoning through global reasoning geometry, and decompose the latent reasoning space into the principal direction and the orthogonal subspace. We empirically show that the principal direction is connected to the main logical form, while the orthogonal subspace is associated with semantic transitions. We then argue that outcome-rewarding methods can make intermediate states crowd near an ``ideal exit'', causing spectral collapse and reducing the information carried by the chain. To address this, we propose a geometric decomposition objective with principal direction alignment and orthogonal subspace uniformization, which preserves the logical form while expanding the orthogonal dimensions in a geometrically interpretable way. Extensive experiments show that our approach consistently improves latent reasoning on difficult mathematical reasoning settings. See $\S$\ref{app:discuss} for discussions and limitations of our work. 

\newpage

\subsection*{AI use statement}

This work used the \smash{\raisebox{-2pt}{\includegraphics[scale=0.017]{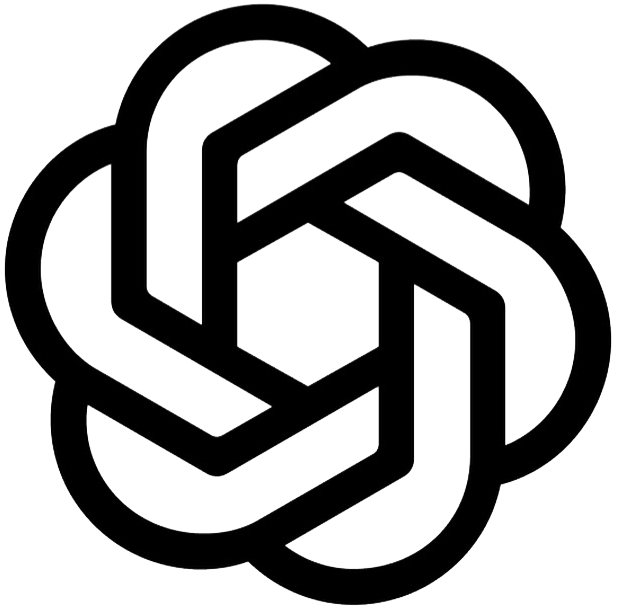}}} GPT-5 family~\citep{gpt5}, mainly including GPT-5.4, 5.5, and 5.6, as research assistants. 
We list the respective roles of the authors and AI in Table~\ref{tab:aiuse}.  
We declare that none of the contributions in this work were made solely by AI; all AI-assisted outputs were reviewed, verified and revised by the authors; the authors take full responsibility for every part of this paper.

\begin{table*}[ht]
\caption{Use of generative AI in this work.}
\label{tab:aiuse}
\centering
\small
\setlength{\tabcolsep}{3pt}
\renewcommand{\arraystretch}{1.15}
\fontsize{7.5pt}{8.5pt}\selectfont
\begin{tabular}{p{0.1\textwidth} p{0.31\textwidth} p{0.27\textwidth} p{0.25\textwidth}}
\toprule[1.2pt]
Activity & What the authors \textbf{MAINLY} did & What AI \textbf{ONLY} did & \makecell[l]{What AI did \textbf{NOT} do \\ in the slightest} \\
\midrule
Research ideation
&
\celllist{0.31\textwidth}{
\item Origination of all insights stated in the contributions
\item Detailed implementation schemes of ideas
}
&
\celllist{0.27\textwidth}{
\item Aid in searches and summaries of relevant literature
\item Discussion of the auxiliary loss design
}
&
\celllist{0.25\textwidth}{
\item Origination of the ideas
}
\\\addlinespace
\midrule
Implement-
ation
&
\celllist{0.31\textwidth}{
\item Provision of detailed function-wise implementation instructions
\item Review, modification, and debugging of code
\item Code execution and result organization
}
&
\celllist{0.27\textwidth}{
\item Aid in coding
}
&
\celllist{0.25\textwidth}{
\item Execution of main experiments, apart from visualization and content-formatting scripts on provided data
}
\\\addlinespace
\midrule
Experiment
&
\celllist{0.31\textwidth}{
\item Core design and execution of all experiments
}
&
\celllist{0.27\textwidth}{
\item Aid in generation of datasets for the empirical studies in $\S$\ref{sec:principal}, see $\S$\ref{app:principal} for details
\item Aid in coding visualization scripts
\item Aid in identifying appropriate evaluation metrics
}
&
\celllist{0.25\textwidth}{
\item Generation of results without experimental evidence
}
\\\addlinespace
\midrule
Mathematical proof
&
\celllist{0.31\textwidth}{
\item Provision of detailed blueprints and proof sketches
\item Review, reconstruction, and formatting of proofs
\item Summarization and formalization of all theorems and conclusions
}
&
\celllist{0.27\textwidth}{
\item Aid in drafting of mathematical proofs
\item Aid in checking details in manually written parts
}
&
\celllist{0.25\textwidth}{
\item Generation of theorem statements
}
\\
\addlinespace
\midrule
Paper writing
&
\celllist{0.31\textwidth}{
\item Conception and organization of the narrative
\item Paragraph-wise drafting of the paper
\item Formatting of Bib\TeX{} references
\item Word-wise proofreading and substantial revisions of AI-assisted content
}
&
\celllist{0.27\textwidth}{
\item Paraphrasing and polishing, strictly following the authors' draft paper
\item Aid in typesetting refinement
\item Aid in paper double-checking
}
&
\celllist{0.25\textwidth}{
\item Generation of original content that depart from the authors' intent
\item Generation of Bib\TeX{} entries
\item Generation of contents in figures or tables
}
\\
\addlinespace
\bottomrule[1.2pt]
\end{tabular}
\end{table*}

\bibliography{iclr2027_conference}

@inproceedings{lrh,
  title={Linguistic regularities in continuous space word representations},
  author={Mikolov, Tom{\'a}{\v{s}} and Yih, Wen-tau and Zweig, Geoffrey},
  booktitle={NAACL},
  pages={746--751},
  year={2013}
}

@inproceedings{lrhgeometry,
  title={The linear representation hypothesis and the geometry of large language models},
  author={Park, Kiho and Choe, Yo Joong and Veitch, Victor},
  booktitle={ICML},
  pages={39643--39666},
  year={2024}
}

@article{lrhorigins,
  title={The origins of representation manifolds in large language models},
  author={Modell, Alexander and Rubin-Delanchy, Patrick and Whiteley, Nick},
  journal={arXiv:2505.18235},
  year={2025}
}

@inproceedings{logicflow,
  title={The geometry of reasoning: Flowing logics in representation space},
  author={Zhou, Yufa and Wang, Yixiao and Yin, Xunjian and Zhou, Shuyan and Zhang, Anru},
  booktitle={ICLR},
  year={2026}
}

@inproceedings{reasontrajectory,
  title={{LLM} reasoning as trajectories: Step-specific representation geometry and correctness signals},
  author={Sun, Lihao and Dong, Hang and Qiao, Bo and Lin, Qingwei and Zhang, Dongmei and Rajmohan, Saravan},
  booktitle={ACL},
  pages={26872--26887},
  year={2026}
}

@inproceedings{geolan,
  title={{GeoLAN}: Geometric Learning of Latent Explanatory Directions in Large Language Models},
  author={Pan, Tianyu and Woodard, Damon L},
  booktitle={ACL Findings},
  pages={5493--5521},
  year={2026}
}

@inproceedings{straighttrajectory,
  title={Large language models implicitly learn to straighten neural sentence trajectories to construct a predictive representation of natural language},
  author={Hosseini, Eghbal and Fedorenko, Evelina},
  booktitle={NeurIPS},
  volume={36},
  pages={43918--43930},
  year={2023}
}

@inproceedings{contextcurvature,
  title={Representational Curvature Modulates Behavioral Uncertainty in Large Language Models},
  author={King, Jack and Fedorenko, Evelina and Hosseini, Eghbal A},
  booktitle={ICML},
  year={2026}
}

@inproceedings{emb2emb,
  title={Shared global and local geometry of language model embeddings},
  author={Lee, Andrew and Weber, Melanie and Vi{\'e}gas, Fernanda and Wattenberg, Martin},
  booktitle={COLM},
  year={2025}
}

@article{craeg,
  title={Decoding in Geometry: Alleviating Embedding-Space Crowding for Complex Reasoning},
  author={Yang, Yixin and Dong, Qingxiu and Sui, Zhifang},
  journal={arXiv:2601.22536},
  year={2026}
}

@inproceedings{ranktrace,
  title={Tracing the representation geometry of language models from pretraining to post-training},
  author={Li, Melody and Agrawal, Kumar Krishna and Ghosh, Arna and Teru, Komal and Santoro, Adam and Lajoie, Guillaume and Richards, Blake},
  booktitle={NeurIPS},
  pages={54691--54724},
  year={2025}
}

@inproceedings{latentreasonsurvey1,
  title={Reasoning beyond language: A comprehensive survey on latent chain-of-thought reasoning},
  author={Chen, Xinghao and Zhao, Anhao and Xia, Heming and Lu, Xuan and Wang, Hanlin and Chen, Yanjun and Zhang, Wei and Wang, Jian and Li, Wenjie and Shen, Xiaoyu},
  booktitle={EMNLP Findings},
  year={2026}
}

@article{latentreasonsurvey2,
  title={Implicit reasoning in large language models: A comprehensive survey},
  author={Li, Jindong and Fu, Yali and Fan, Li and Liu, Jiahong and Shu, Yao and Qin, Chengwei and Yang, Menglin and King, Irwin and Ying, Rex},
  journal={arXiv:2509.02350},
  year={2025}
}

@article{icotkd,
  title={Implicit chain of thought reasoning via knowledge distillation},
  author={Deng, Yuntian and Prasad, Kiran and Fernandez, Roland and Smolensky, Paul and Chaudhary, Vishrav and Shieber, Stuart},
  journal={arXiv:2311.01460},
  year={2023}
}

@inproceedings{coconut,
  title={Training large language models to reason in a continuous latent space},
  author={Hao, Shibo and Sukhbaatar, Sainbayar and Su, DiJia and Li, Xian and Hu, Zhiting and Weston, Jason and Tian, Yuandong},
  booktitle={COLM},
  year={2025}
}

@inproceedings{codi,
  title={{CODI}: Compressing chain-of-thought into continuous space via self-distillation},
  author={Shen, Zhenyi and Yan, Hanqi and Zhang, Linhai and Hu, Zhanghao and Du, Yali and He, Yulan},
  booktitle={EMNLP},
  pages={677--693},
  year={2025}
}

@inproceedings{pccot,
  title={Parallel continuous chain-of-thought with {Jacobi} iteration},
  author={Wu, Haoyi and Teng, Zhihao and Tu, Kewei},
  booktitle={EMNLP},
  pages={914--926},
  year={2025}
}

@inproceedings{simcot,
  title={{SIM-CoT}: Supervised implicit chain-of-thought},
  author={Wei, Xilin and Liu, Xiaoran and Zang, Yuhang and Dong, Xiaoyi and Cao, Yuhang and Wang, Jiaqi and Qiu, Xipeng and Lin, Dahua},
  booktitle={ICLR},
  year={2026}
}

@inproceedings{kava,
  title={{KaVa}: Latent reasoning via compressed {KV}-cache distillation},
  author={Kuzina, Anna and Pioro, Maciej and Ehteshami Bejnordi, Babak},
  booktitle={ICLR},
  year={2026}
}

@inproceedings{heima,
  title={Efficient reasoning with hidden thinking},
  author={Shen, Xuan and Wang, Yizhou and Zhou, Yufa and Shi, Xiangxi and Zhao, Pu and Wang, Yanzhi and Gu, Jiuxiang},
  booktitle={ICML},
  year={2026}
}

@inproceedings{selr,
  title={Think in Latent, Explain in Language: Self-Explainable Latent Reasoning},
  author={Zhao, Dayuan and Cao, Shengcao and Wang, Yu-Xiong and Gui, Liang-Yan},
  booktitle={ICML},
  year={2026}
}

@article{lori,
  title={{LoRi}: Low-Rank Distillation for Implicit Reasoning},
  author={Solgi, Ryan and Tian, Jiayi and Zhang, Zheng},
  journal={arXiv:2606.05315},
  year={2026}
}

@inproceedings{hrpo,
  title={Hybrid latent reasoning via reinforcement learning},
  author={Yue, Zhenrui and Jin, Bowen and Zeng, Huimin and Zhuang, Honglei and Qin, Zhen and Yoon, Jinsung and Shang, Lanyu and Han, Jiawei and Wang, Dong},
  booktitle={NeurIPS},
  pages={5501--5530},
  year={2025}
}

@inproceedings{colar,
  title={Think silently, think fast: Dynamic latent compression of {LLM} reasoning chains},
  author={Tan, Wenhui and Li, Jiaze and Ju, Jianzhong and Luo, Zhenbo and Song, Ruihua and Luan, Jian},
  booktitle={NeurIPS},
  pages={4646--4668},
  year={2025}
}

@article{icot,
  title={From explicit {CoT} to implicit {CoT}: Learning to internalize {CoT} step by step},
  author={Deng, Yuntian and Choi, Yejin and Shieber, Stuart},
  journal={arXiv:2405.14838},
  year={2024}
}

@article{ccot,
  title={Compressed chain of thought: Efficient reasoning through dense representations},
  author={Cheng, Jeffrey and Van Durme, Benjamin},
  journal={arXiv:2412.13171},
  year={2024}
}

@inproceedings{semcot,
  title={{SemCoT}: Accelerating chain-of-thought reasoning through semantically-aligned implicit tokens},
  author={He, Yinhan and Zheng, Wendy and Zhu, Yaochen and Zheng, Zaiyi and Su, Lin and Vasudevan, Sriram and Guo, Qi and Hong, Liangjie and Li, Jundong},
  booktitle={NeurIPS},
  pages={43455--43485},
  year={2025}
}

@inproceedings{lsrl,
  title={{LSRL}: Process-Supervised {GRPO} on Latent Recurrent States Improves Mathematical Reasoning},
  author={Ren, Hangliang},
  booktitle={EMNLP Findings},
  pages={12534--12545},
  year={2025}
}

@article{latentthink,
  title={Do latent tokens think? a causal and adversarial analysis of chain-of-continuous-thought},
  author={Zhang, Yuyi and Tang, Boyu and Ju, Tianjie and Duan, Sufeng and Liu, Gongshen},
  journal={arXiv:2512.21711},
  year={2025}
}

@inproceedings{latentsupervision,
  title={What Makes Effective Supervision in Latent Chain-of-Thought: An Information-Theoretic Analysis},
  author={Chen, Xinghao and Leong, Chak Tou and Guo, Wenjin and Wang, Jian and Li, Wenjie and Shen, Xiaoyu},
  booktitle={ICML},
  year={2026}
}

@inproceedings{wider,
  title={Think Wider: Mitigating Latent Rank Collapse in Implicit Chain-of-Thought Reasoning},
  author={Hao, Yuwen and Yang, Menglin},
  booktitle={EMNLP Findings},
  year={2026}
}

@inproceedings{superposition,
  title={Reasoning by superposition: A theoretical perspective on chain of continuous thought},
  author={Zhu, Hanlin and Hao, Shibo and Hu, Zhiting and Jiao, Jiantao and Russell, Stuart J and Tian, Yuandong},
  booktitle={NeurIPS},
  pages={79931--79963},
  year={2025}
}

@inproceedings{superpositionemergence,
  title={Emergence of superposition: Unveiling the training dynamics of chain of continuous thought},
  author={Zhu, Hanlin and Hao, Shibo and Hu, Zhiting and Jiao, Jiantao and Russell, Stuart and Tian, Yuandong},
  booktitle={ICLR},
  year={2026}
}

@inproceedings{outcomeexploration,
  title={Outcome-based exploration for {LLM} reasoning},
  author={Song, Yuda and Kempe, Julia and Munos, Remi},
  booktitle={NeurIPS Workshop on Aligning Reinforcement Learning Experimentalists and Theorists},
  year={2025}
}

@inproceedings{softthinking,
  title={Soft thinking: Unlocking the reasoning potential of {LLM}s in continuous concept space},
  author={Zhang, Zhen and He, Xuehai and Yan, Weixiang and Shen, Ao and Zhao, Chenyang and Wang, Xin},
  booktitle={NeurIPS},
  pages={168990--169012},
  year={2025}
}

@inproceedings{swireasoning,
  title={{SwiReasoning}: Switch-thinking in latent and explicit for pareto-superior reasoning {LLM}s},
  author={Shi, Dachuan and Asi, Abedelkadir and Li, Keying and Yuan, Xiangchi and Pan, Leyan and Lee, Wenke and Xiao, Wen},
  booktitle={ICLR},
  year={2026}
}

@inproceedings{softcot,
  title={{SoftCoT}: Soft chain-of-thought for efficient reasoning with {LLM}s},
  author={Xu, Yige and Guo, Xu and Zeng, Zhiwei and Miao, Chunyan},
  booktitle={ACL},
  pages={23336--23351},
  year={2025}
}

@inproceedings{cot,
  title={Chain-of-thought prompting elicits reasoning in large language models},
  author={Wei, Jason and Wang, Xuezhi and Schuurmans, Dale and Bosma, Maarten and Xia, Fei and Chi, Ed and Le, Quoc V and Zhou, Denny and others},
  booktitle={NeurIPS},
  pages={24824--24837},
  year={2022}
}

@inproceedings{orm2,
  title={Logical reasoning with outcome reward models for test-time scaling},
  author={Thatikonda, Ramya Keerthy and Buntine, Wray and Shareghi, Ehsan},
  booktitle={EMNLP},
  pages={26102--26112},
  year={2025}
}

@inproceedings{tot,
  title={Tree of thoughts: Deliberate problem solving with large language models},
  author={Yao, Shunyu and Yu, Dian and Zhao, Jeffrey and Shafran, Izhak and Griffiths, Tom and Cao, Yuan and Narasimhan, Karthik},
  booktitle={NeurIPS},
  pages={11809--11822},
  year={2023}
}

@inproceedings{got,
  title={Graph of thoughts: Solving elaborate problems with large language models},
  author={Besta, Maciej and Blach, Nils and Kubicek, Ales and Gerstenberger, Robert and Podstawski, Michal and Gianinazzi, Lukas and Gajda, Joanna and Lehmann, Tomasz and Niewiadomski, Hubert and Nyczyk, Piotr and others},
  booktitle={AAAI},
  volume={38},
  number={16},
  pages={17682--17690},
  year={2024}
}

@inproceedings{reschedule,
  title={Scheduling your {LLM} reinforcement learning with reasoning trees},
  author={Wang, Hong and Hao, Zhezheng and Luo, Jian and Wei, Chenxing and Shu, Yao and Liu, Lei and Lin, Qiang and Dong, Hande and Chen, Jiawei},
  booktitle={ICLR},
  year={2026}
}

@inproceedings{filler,
  title={{ConciseRL}: Conciseness-Guided Reinforcement Learning for Efficient Reasoning Models},
  author={Dumitru, Razvan-Gabriel and Peteleaza, Darius and Yadav, Vikas and Pan, Liangming},
  booktitle={EMNLP Findings},
  pages={17099--17123},
  year={2025}
}

@inproceedings{matherror1,
  title={Evaluating mathematical reasoning of large language models: A focus on error identification and correction},
  author={Li, Xiaoyuan and Wang, Wenjie and Li, Moxin and Guo, Junrong and Zhang, Yang and Feng, Fuli},
  booktitle={ACL Findings},
  pages={11316--11360},
  year={2024}
}

@inproceedings{matherror2,
  title={Subtle errors in reasoning: Preference learning via error-injected self-editing},
  author={Xu, Kaishuai and Yu, Tiezheng and Hou, Wenjun and Cheng, Yi and Leong, Chak Tou and Li, Liangyou and Jiang, Xin and Shang, Lifeng and Liu, Qun and Li, Wenjie},
  booktitle={ACL},
  pages={31184--31203},
  year={2025}
}

@inproceedings{lasttoken1,
  title={Calibrating reasoning in language models with internal consistency},
  author={Xie, Zhihui and Guo, Jizhou and Yu, Tong and Li, Shuai},
  booktitle={NeurIPS},
  pages={114872--114901},
  year={2024}
}

@article{rema,
  title={{REMA}: A unified reasoning manifold framework for interpreting large language model},
  author={Li, Bo and Deng, Guanzhi and Chen, Ronghao and Yue, Junrong and Zhang, Shuo and Zhao, Qinghua and Song, Linqi and Wen, Lijie},
  journal={arXiv:2509.22518},
  year={2025}
}

@article{georeason,
  title={Where Does Reasoning Break? Step-Level Hallucination Detection via Hidden-State Transport Geometry},
  author={Alvarez, Tyler and Baheri, Ali},
  journal={arXiv:2605.13772},
  year={2026}
}

@inproceedings{structuredreason,
  title={Structured reasoning for {LLMs}: A unified framework for efficiency and explainability},
  author={Dong, Yubo and Fan, Hehe and Zhu, Linchao and Yang, Yi},
  booktitle={ICLR},
  year={2026}
}

@inproceedings{reasonscaffold,
  title={Reasoning scaffolding: Distilling the flow of thought from {LLM}s},
  author={Wen, Xiangyu and Huang, Junhua and Li, Zeju and Li, Min and Zhong, Jianyuan and Xu, Zhijian and Yuan, Mingxuan and Huang, Yongxiang and Xu, Qiang},
  booktitle={ICLR},
  year={2026}
}

@article{mrl,
  title={On the resultant of a large number of vibrations of the same pitch and of arbitrary phase},
  author={Rayleigh, Lord},
  journal={The London, Edinburgh, and Dublin Philosophical Magazine and Journal of Science},
  volume={10},
  number={60},
  pages={73--78},
  year={1880}
}

@inproceedings{reasonops,
  title={{ReasonOps}: Operator Segmentation for {LLM} Reasoning Traces},
  author={Lee, Daniel and Queen, Owen and Zou, James},
  booktitle={ICML Workshop on Mechanistic Interpretability},
  year={2026}
}

@inproceedings{reasonexplore,
  title={Reasoning with exploration: An entropy perspective},
  author={Cheng, Daixuan and Huang, Shaohan and Zhu, Xuekai and Dai, Bo and Zhao, Xin and Zhang, Zhenliang and Wei, Furu},
  booktitle={AAAI},
  volume={40},
  number={36},
  pages={30377--30385},
  year={2026}
}

@article{kd,
  title={Distilling the knowledge in a neural network},
  author={Hinton, Geoffrey and Vinyals, Oriol and Dean, Jeff},
  journal={arXiv:1503.02531},
  year={2015}
}

@inproceedings{bptt,
  title={Backpropagation through time: what it does and how to do it},
  author={Werbos, Paul J},
  journal={Proceedings of the IEEE},
  volume={78},
  number={10},
  pages={1550--1560},
  year={1990},
  publisher={IEEE}
}

@article{baillonhaddad,
  title={Quelques propri{\'e}t{\'e}s des op{\'e}rateurs angle-born{\'e}s et n-cycliquement monotones},
  author={Baillon, Jean-Bernard and Haddad, Georges},
  journal={Israel Journal of Mathematics},
  volume={26},
  number={2},
  pages={137--150},
  year={1977}
}

@inproceedings{mcr2,
  title={Learning diverse and discriminative representations via the principle of maximal coding rate reduction},
  author={Yu, Yaodong and Chan, Kwan Ho Ryan and You, Chong and Song, Chaobing and Ma, Yi},
  booktitle={NeurIPS},
  pages={9422--9434},
  year={2020}
}

@article{draftthinking,
  title={Draft-Thinking: Learning Efficient Reasoning in Long Chain-of-Thought {LLMs}},
  author={Cao, Jie and Lin, Tianwei and Fan, Zhenxuan and Yuan, Bo and Zhao, Ziyuan and Yan, Rolan and Zhang, Wenqiao and Tang, Siliang},
  journal={arXiv:2603.00578},
  year={2026}
}

@article{qwen3,
  title={{Qwen3} technical report},
  author={Yang, An and Li, Anfeng and Yang, Baosong and Zhang, Beichen and Hui, Binyuan and Zheng, Bo and Yu, Bowen and Gao, Chang and Huang, Chengen and Lv, Chenxu and others},
  journal={arXiv:2505.09388},
  year={2025}
}

@article{innerspeech,
  title={Inner speech: Development, cognitive functions, phenomenology, and neurobiology},
  author={Alderson-Day, Ben and Fernyhough, Charles},
  journal={Psychological Bulletin},
  volume={141},
  number={5},
  pages={931--965},
  year={2015},
  publisher={American Psychological Association}
}

@article{neuralgeometry1,
  title={Orthogonal representations for robust context-dependent task performance in brains and neural networks},
  author={Flesch, Timo and Juechems, Keno and Dumbalska, Tsvetomira and Saxe, Andrew and Summerfield, Christopher},
  journal={Neuron},
  volume={110},
  number={7},
  pages={1258--1270},
  year={2022}
}

@article{neuralgeometry2,
  title={Subspace partitioning in the human prefrontal cortex resolves cognitive interference},
  author={Weber, Jan and Iwama, Gabriela and Solbakk, Anne-Kristin and Blenkmann, Alejandro O and Larsson, Pal G and Ivanovic, Jugoslav and Knight, Robert T and Endestad, Tor and Helfrich, Randolph},
  journal={Proceedings of the National Academy of Sciences},
  volume={120},
  number={28},
  pages={e2220523120},
  year={2023}
}

@article{neuralgeometry3,
  title={Task structure tailors the geometry of neural representations in human lateral prefrontal cortex},
  author={Bhandari, Apoorva and Keglovits, Haley and Buyukyazgan, Defne and Badre, David},
  journal={bioRxiv},
  year={2025}
}

@article{gsm8k,
  title={Training verifiers to solve math word problems},
  author={Cobbe, Karl and Kosaraju, Vineet and Bavarian, Mohammad and Chen, Mark and Jun, Heewoo and Kaiser, Lukasz and Plappert, Matthias and Tworek, Jerry and Hilton, Jacob and Nakano, Reiichiro and others},
  journal={arXiv:2110.14168},
  year={2021}
}

@inproceedings{gsm8khard,
  title={{PAL}: Program-aided language models},
  author={Gao, Luyu and Madaan, Aman and Zhou, Shuyan and Alon, Uri and Liu, Pengfei and Yang, Yiming and Callan, Jamie and Neubig, Graham},
  booktitle={ICML},
  pages={10764--10799},
  year={2023}
}

@inproceedings{math,
  title={Measuring mathematical problem solving with the {MATH} dataset},
  author={Hendrycks, Dan and Burns, Collin and Kadavath, Saurav and Arora, Akul and Basart, Steven and Tang, Eric and Song, Dawn and Steinhardt, Jacob},
  booktitle={NeurIPS},
  year={2021}
}

@article{numinamath,
  title={{NuminaMath}: The largest public dataset in ai4maths with 860k pairs of competition math problems and solutions},
  author={Li, Jia and Beeching, Edward and Tunstall, Lewis and Lipkin, Ben and Soletskyi, Roman and Huang, Shengyi and Rasul, Kashif and Yu, Longhui and Jiang, Albert Q and Shen, Ziju and others},
  year={2024},
  url={https://huggingface.co/datasets/AI-MO/NuminaMath-CoT}
}

@inproceedings{commonsenseqa,
  title={{CommonsenseQA}: A question answering challenge targeting commonsense knowledge},
  author={Talmor, Alon and Herzig, Jonathan and Lourie, Nicholas and Berant, Jonathan},
  booktitle={NAACL},
  pages={4149--4158},
  year={2019}
}

@inproceedings{lora,
  title={{LoRA}: Low-rank adaptation of large language models},
  author={Hu, Edward J and Shen, Yelong and Wallis, Phillip and Allen-Zhu, Zeyuan and Li, Yuanzhi and Wang, Shean and Wang, Lu and Chen, Weizhu},
  booktitle={ICLR},
  year={2022}
}

@inproceedings{zero,
  title={{ZeRO}: Memory optimizations toward training trillion parameter models},
  author={Rajbhandari, Samyam and Rasley, Jeff and Ruwase, Olatunji and He, Yuxiong},
  booktitle={SC20},
  pages={1--16},
  year={2020},
  organization={IEEE}
}

@misc{gpt5,
  author={OpenAI},
  title={Introducing {GPT}‑5},
  howpublished={\url{https://openai.com/index/introducing-gpt-5/}},
  year={2025}
}
\bibliographystyle{iclr2027_conference}

\newpage
\appendix
\startcontents[appendix]
\printcontents[appendix]{}{0}{\section*{Appendix Contents}} 

\newpage
\section{Proofs}

\subsection{Proof of Theorem \ref{thm:convergence}}  \label{app:convergenceproof}
\noindent\textbf{Theorem \ref{thm:convergence}} (Training-time convergence of latent chain).
{\it 
Assume for every sample $x$, there exists a unique ideal $\texttt{<CoT-Exit>}$ state $\texttt{e}:=\arg\min_z\mathcal L(z)$ with $\nabla_z\mathcal L(\texttt{e})=0$. That is, the training loss $\mathcal L(z)$ tends to make the latent chain $\mathcal Z=(z_i)_{i=1}^{K}$, $K\ge2$ end at $\texttt{e}$ before entering the answer space. If $\mathcal L(z)$ is differentiable and convex over each latent state $z\in\mathbb R^d$, and its gradient is $L_g$-Lipschitz continuous for any $z_i,z_j\in\mathcal Z\cup\{\texttt{e}\}$, namely $\Vert\nabla_z\mathcal L(z_i)-\nabla_z\mathcal L(z_j)\Vert\le L_g\Vert z_i-z_j\Vert$, then, under a first-order linear approximation to the Transformer architecture:

(1) For any $z_k\ne\texttt{e}$, $k=2,\ldots,K$ we have
\begin{equation}
\Vert z_k^{(t+1)}-\texttt{e}\Vert^2\le \Vert z_k^{(t)}-\texttt{e}\Vert^2-\underbrace{\eta\left(\frac{2}{L_g}-\eta\right)\Vert\nabla_z\mathcal L(z_k^{(t)})\Vert^2}_{\ge0}
\vspace{-1.5em}
\end{equation}
where the learning rate $0<\eta<2/L_g$. 

(2) The $\ell_2$ distance from each state $z_k, k \ne 1$ to $\texttt{e}$ converges to zero as training steps increase.
}

\begin{proof}

(1) By the first-order property of convex functions:
\begin{equation}
\mathcal L(\texttt{e})\ge \mathcal L(z_k)+\left\langle\nabla_z\mathcal L(z_k),\texttt{e}-z_k\right\rangle
\Rightarrow
\left\langle\nabla_z\mathcal L(z_k),z_k-\texttt{e}\right\rangle\ge \mathcal L(z_k)-\mathcal L(\texttt{e})>0
\end{equation}
Thus, the descent direction $-\nabla_z\mathcal L(z_k)$ always has a component pointing from $z_k$ toward $\texttt{e}$.

Since $\mathcal L$ is convex in $z_k$ and $\nabla_z\mathcal L(z_k)$ is $L_g$-Lipschitz continuous, the Baillon-Haddad theorem~\citep{baillonhaddad} gives
\begin{align}
\left\langle\nabla_z\mathcal L(z_k)-\nabla_z\mathcal L(\texttt{e}),z_k-\texttt{e}\right\rangle
&\ge \frac1{L_g}\Vert\nabla_z\mathcal L(z_k)-\nabla_z\mathcal L(\texttt{e})\Vert^2 \\
(\nabla_{z} \mathcal{L}(\texttt{e})=0) \Rightarrow \qquad\qquad
\left\langle\nabla_z\mathcal L(z_k),z_k-\texttt{e}\right\rangle &\ge  \frac1{L_g}\Vert\nabla_z\mathcal L(z_k)\Vert^2
\end{align}
Assume that each latent state is updated by $z_k^{(t+1)}\leftarrow z_k^{(t)}-\eta\nabla_z\mathcal L(z_k^{(t)})$. Then
\begin{align}
\Vert z_k^{(t+1)}-\texttt{e}\Vert^2
&=\Vert z_k^{(t)}-\texttt{e}-\eta\nabla_z\mathcal L(z_k^{(t)})\Vert^2\\
&=\Vert z_k^{(t)}-\texttt{e}\Vert^2
-2\eta\left\langle\nabla_z\mathcal L(z_k^{(t)}),z_k^{(t)}-\texttt{e}\right\rangle
+\eta^2\Vert\nabla_z\mathcal L(z_k^{(t)})\Vert^2\\
&\le \Vert z_k^{(t)}-\texttt{e}\Vert^2
-\eta\left(\frac2{L_g}-\eta\right)\Vert\nabla_z\mathcal L(z_k^{(t)})\Vert^2 \label{eq:convergeresult}
\end{align}
which means that $\Vert z_k^{(t)}-\texttt{e}\Vert^2$ is non-increasing when $0<\eta<2/L_g$.

(2) Summing the inequality \eqref{eq:convergeresult} over training steps gives
\begin{equation}
\eta\left(\frac2{L_g}-\eta\right)\sum_{t=0}^{T-1}\Vert\nabla_z\mathcal L(z_k^{(t)})\Vert^2\le \Vert z_k^{(0)}-\texttt{e}\Vert^2
\end{equation}
for any $T$. Since the sum is bounded for arbitrarily large $T$, we have $\lim_{t\to\infty}\Vert\nabla_z\mathcal L(z_k^{(t)})\Vert=0$. By the Bolzano-Weierstrass theorem, there exists a sub-chain $(z_k^{(t_j)}), t_1<t_2<\ldots$ with average state $\bar{z}_k$ such that $\lim_{j\to \infty} z_k^{(t_j)} = \bar{z}_k$. The sub-chain also satisfies $\lim_{j\to \infty}\nabla_{z} \mathcal{L}(z_k^{(t_j)}) = 0$. We know from the gradient $L_g$-Lipschitz continuity that
\begin{equation}
\Vert\nabla_z\mathcal L(z_k^{(t_j)})-\nabla_z\mathcal L(\bar z_k)\Vert\le L_g\Vert z_k^{(t_j)}-\bar z_k\Vert
\end{equation}
So when $t\to \infty$, $\lim_{j\to \infty}\Vert \nabla_z\mathcal L(z_k^{(t_j)}) -\nabla_z\mathcal L(\bar z_k)\Vert \to 0$ and thus $\lim_{j\to \infty}\nabla_{z} \mathcal{L}(z_k^{(t_j)}) = \nabla_z\mathcal L(\bar z_k) = 0$. This marks $\bar z_k$ the ideal \texttt{<CoT-Exit>} so we have $\texttt{e} = \bar{z}_k$. 

Now we look at the convergence of the distance sequence $\Vert z_k^{(t)}-\texttt{e}\Vert$. We know that $0 \le \Vert z_k^{(t+1)}-\texttt{e}\Vert^2 \le \Vert z_k^{(t)}-\texttt{e}\Vert^2$ when $0<\eta<2/L_g$, so it is convergent. Taking the subsequence $(\Vert z_k^{(t_j)}-\texttt{e}\Vert)_{t_j}$, we have $\lim_{j\to\infty}\Vert z_k^{(t_j)}-\texttt{e}\Vert = \Vert \texttt{e} - \texttt{e}\Vert =0$; so $\lim_{t\to\infty}\Vert z_k^{(t)}-\texttt{e}\Vert =0$ holds for the entire sequence.

\end{proof}

\subsection{Proof of Theorem \ref{thm:spectrum}}  \label{app:spectrumproof}
\noindent\textbf{Theorem \ref{thm:spectrum}} (Collapse of the orthogonal subspace).
{\it 
Let $\mathcal Z$ be a latent chain that converges to the ideal $\texttt{<CoT-Exit>}$ state $\texttt{e}$, with $\Vert z_k-\texttt{e}\Vert\le\varepsilon$ for $k=2,\ldots,K$ where $0\le\varepsilon<\Vert z_1-\texttt{e}\Vert$. Denote the average state by $\bar z:=\frac1K\sum_{k=1}^{K}z_k$, the covariance matrix by $\operatorname{Cov}(\mathbf Z):=\frac1K\sum_{k=1}^{K}(z_k-\bar z)(z_k-\bar z)^\top$, and its eigenvalues by $\lambda_1\ge\lambda_2\ge\cdots\ge0$. Then we have
\begin{equation}
\sum_{i\ge2}\lambda_i\le \frac{K\varepsilon^2}{\left(\Vert z_1-\texttt{e}\Vert-\varepsilon\right)^2}\lambda_1
\end{equation}
}

\begin{proof}

Let $\bar z_{2:K}:=\frac1{K-1}\sum_{k=2}^{K}z_k$ be the average state excluding $\texttt{<CoT-Entrance>}$. The covariance of $\mathcal Z$ can be decomposed as
\begin{equation}
\operatorname{Cov}(\mathbf Z)=
\underbrace{\frac{K-1}{K^2}(z_1-\bar z_{2:K})(z_1-\bar z_{2:K})^\top}_{\texttt{<CoT-Entrance>},\operatorname{rank}=1}
+\underbrace{\frac1K\sum_{k=2}^{K}(z_k-\bar z_{2:K})(z_k-\bar z_{2:K})^\top}_{\mathcal Z\backslash\texttt{<CoT-Entrance>}}
\end{equation}
Both terms are positive semi-definite. Thus,
\begin{align}
\lambda_1
&\ge \left(\frac{z_1-\bar z_{2:K}}{\Vert z_1-\bar z_{2:K}\Vert}\right)^\top\operatorname{Cov}(\mathbf Z)\left(\frac{z_1-\bar z_{2:K}}{\Vert z_1-\bar z_{2:K}\Vert}\right)\\
&\ge \frac{K-1}{K^2}\left(\frac{z_1-\bar z_{2:K}}{\Vert z_1-\bar z_{2:K}\Vert}\right)^\top
(z_1-\bar z_{2:K})(z_1-\bar z_{2:K})^\top
\left(\frac{z_1-\bar z_{2:K}}{\Vert z_1-\bar z_{2:K}\Vert}\right)\\
&= \frac{K-1}{K^2}\Vert z_1-\bar z_{2:K}\Vert^2
\label{eq:eigenone}
\end{align}
So
\begin{align}
\smash{\sum_{i\ge2}\lambda_i}
&=\operatorname{tr}(\operatorname{Cov}(\mathbf Z))-\lambda_1\\
&=\smash{\underbrace{\frac{K-1}{K^2}\Vert z_1-\bar z_{2:K}\Vert^2-\lambda_1}_{\le0}}
+\frac1K\sum_{k=2}^{K}\Vert z_k-\bar z_{2:K}\Vert^2\\
&\le \frac1K\sum_{k=2}^{K}\Vert z_k-\bar z_{2:K}\Vert^2
\label{eq:eigensum}
\end{align}
Next we discuss the distance between $z_k$ and $\texttt{e}$. We can first obtain that
\begin{align}
\sum_{k=2}^K\Vert z_k-e \Vert^2 
&=\sum_{k=2}^K\Vert (z_k-\bar z_{2:K})+(\bar z_{2:K}-\texttt{e}) \Vert^2 
\\
&=\sum_{k=2}^K\Vert z_k-\bar z_{2:K}\Vert ^2 +2\left\langle
\smash{\underbrace{\sum_{k=2}^K (z_k-\bar z_{2:K})}_{0}},
\bar z_{2:K}-\texttt{e}
\right\rangle +(K-1)\Vert \bar z_{2:K}-\texttt{e}\Vert ^2 \\
&=\sum_{k=2}^K\Vert z_k-\bar z_{2:K} \Vert^2
+(K-1)\Vert\bar z_{2:K}-\texttt{e}\Vert^2 \\
&\ge \sum_{k=2}^K\Vert z_k-\bar z_{2:K} \Vert^2
\end{align}

As $\Vert z_k-e\Vert\leq\varepsilon$, $\sum_{k=2}^K\Vert z_k-\bar z_{2:K}\Vert^2 \le \sum_{k=2}^{K} \varepsilon^2 = (K-1)\varepsilon^2$. Substituting into \eqref{eq:eigensum} gives
\begin{equation}
\sum_{i\ge2}\lambda_i\le \frac{K-1}{K}\varepsilon^2
\label{eq:eigensum2}
\end{equation}
On the other hand,
\begin{equation}
\Vert\bar z_{2:K}-\texttt{e}\Vert
=
\left\Vert\frac1{K-1}\sum_{k=2}^{K}(z_k-\texttt{e})\right\Vert
\le \frac1{K-1}\sum_{k=2}^{K}\Vert z_k-\texttt{e}\Vert
\le \varepsilon
\end{equation}
So
\begin{equation}
\Vert z_1-\bar z_{2:K}\Vert
\ge \Vert z_1-\texttt{e}\Vert-\Vert\bar z_{2:K}-\texttt{e}\Vert
\ge \Vert z_1-\texttt{e}\Vert-\varepsilon
\end{equation}
Substituting this into \eqref{eq:eigenone} gives
\begin{equation}
\lambda_1\ge \frac{K-1}{K^2}\left(\Vert z_1-\texttt{e}\Vert-\varepsilon\right)^2
\label{eq:eigenone2}
\end{equation}
Combining \eqref{eq:eigensum2} and \eqref{eq:eigenone2} to obtain the final result:
\begin{equation}
\sum_{i\ge2}\lambda_i
\le
\frac{K\varepsilon^2}{\left(\Vert z_1-\texttt{e}\Vert-\varepsilon\right)^2}\lambda_1
\end{equation}

\end{proof}

\subsection{Proof of Theorem \ref{thm:codingrate}}  \label{app:codingrateproof}
\noindent\textbf{Theorem \ref{thm:codingrate}} (Uniform orthogonal spectrum maximizes coding rate).
{\it 
Define the coding rate of $\mathcal Z$ as
\begin{equation}
R(\mathcal Z,\epsilon):=\frac12\log\det\left(\mathbf I_r+\frac d{K\epsilon^2}\boldsymbol{\Sigma}^2\right)
\end{equation}
where the distortion $\epsilon>0$. When the total spectral mass $\operatorname{tr}(\boldsymbol{\Sigma}^2)/K$ and the principal spectral mass $m^\rightarrow=\frac{\lambda_1}{\operatorname{tr}(\boldsymbol{\Sigma}^2)/K}$ are fixed, $R(\mathcal Z,\epsilon)$ is maximized if $\lambda_2=\cdots=\lambda_r$.
}

\begin{proof}

Since $\lambda_i=\sigma_i^2/K$, the coding rate can be written as
\begin{equation}
R(\mathcal Z,\epsilon) =\frac12\log\det\left(\mathbf I_r+\frac d{K\epsilon^2}\boldsymbol{\Sigma}^2\right)
=\frac12\log\prod_{i=1}^{r}\left(1+\frac{d\lambda_i}{\epsilon^2}\right)
\end{equation}
Because both the total spectral mass and the principal spectral mass $m^\rightarrow$ are fixed, $\lambda_1$ and the residual spectral sum $\sum_{i=2}^{r}\lambda_i=\frac{1-m^\rightarrow}{m^\rightarrow}\lambda_1$ are also fixed. Thus, we can decompose the coding rate into the principal and the orthogonal parts:
\begin{equation}
R(\mathcal Z,\epsilon)=
\underbrace{\frac12\log\left(1+\frac{d\lambda_1}{\epsilon^2}\right)}_{\text{constant}}
+\frac12\sum_{i=2}^{r}\log\left(1+\frac{d\lambda_i}{\epsilon^2}\right)
\end{equation}
So maximizing $R(\mathcal Z,\epsilon)$ is equivalent to optimizing the second term of the RHS. In this case, $R(\mathcal Z,\epsilon)$ is strictly concave with respect to the orthogonal spectrum, since 
\begin{equation}
\frac{\partial^2}{\partial\lambda_i^2}
\left(\frac12\log\left(1+\frac{d\lambda_i}{\epsilon^2}\right)\right)
=
-\frac{d^2}{2(\epsilon^2+d\lambda_i)^2}<0
\end{equation}
for all $\lambda_i \ge 0$. By Jensen's inequality,
\begin{align}
\frac1{r-1}\sum_{i=2}^{r}\frac12\log\left(1+\frac{d\lambda_i}{\epsilon^2}\right)
&\le
\frac12\log\left(1+\frac{d}{(r-1)\epsilon^2}\sum_{i=2}^{r}\lambda_i\right)\\
\left(\sum_{i=2}^r\lambda_i = \frac{1-m^\rightarrow}{m^\rightarrow}\lambda_1\right)
\Rightarrow \qquad\qquad
&=
\frac12\log\left(1+\frac{d(1-m^\rightarrow)\lambda_1}{(r-1)m^\rightarrow\epsilon^2}\right)
\end{align}
Therefore, $R(\mathcal Z,\epsilon)$ is maximized when $\lambda_2=\cdots=\lambda_r$, which gives 
\begin{equation}
\max R(\mathcal Z,\epsilon) =
\frac12\log\left(1+\frac{d\lambda_1}{\epsilon^2}\right)
+
\frac{r-1}{2}
\log\left(
1+
\frac{d(1-m^\rightarrow)\lambda_1}
{(r-1)m^\rightarrow\epsilon^2}
\right)
\end{equation}

\end{proof}

\section{Additional Empirical Study Results}

\begin{table*}[t]
\centering
\caption{Full version of Table~\ref{tab:cotexample}: question examples and reasoning templates of every question groups used in our empirical experiments.
}
\label{tab:fullcot}
\begin{threeparttable}
\setlength{\tabcolsep}{4pt}
\begin{adjustbox}{width=\textwidth,center}
{\fontsize{5pt}{6pt}\selectfont
\begin{tabularx}{\linewidth}{>{\hsize=0.5\hsize}X>{\hsize=0.9\hsize}X>{\hsize=0.9\hsize}X>{\hsize=1.35\hsize}X>{\hsize=1.35\hsize}X}
\toprule[0.12em]
Description & Question \#1 & Question \#2 & Reasoning template 1 & Reasoning template 2 \\
\midrule\midrule
\rowcolor{gray!0.9} \multicolumn{5}{c}{GSM8K samples} \\
\Cell{
\textbf{Question group \#1} \\ \\
\textit{Total sum of the first, second, and last (0) parts}
}
& \Cell{
\textit{``Billy sells CDs. He has 1,250 customers on Wednesday. His first 500 customers buy 3 CDs each. His next 450 customers buy 8 CDs each. His last 300 customers do not buy any CDs. How many CDs does Billy sell on Wednesday?''\\
\textbf{Answer: 5100}}
}
& \Cell{
\textit{``At an arcade counter, the first 125,000 kids win 8 tokens each. The next 175,000 kids win 3 tokens each. The last 120,000 kids win none. How many tokens are handed out in total?''\\
\textbf{Answer: 1525000}}
}
& \Cell{
\textit{``The first part contributes 500 * 3 = 1,500. The second part contributes 450 * 8 = 3,600. The remaining part contributes 0, so the total is 1,500 + 3,600 + 0 = 5,100.''}
}
& \Cell{
\textit{``If all 1,250 cases contributed 3 each, the total would be 1,250 * 3 = 3,750. The second group differs from that baseline by 8 - 3 per case, so the adjustment is 450 * (8 - 3) = 2,250. The last group gives none, so remove 300 * 3 = 900, leaving 3,750 + 2,250 - 900 = 5,100.''}
} \\
\midrule
\Cell{
\textbf{Question group \#2} \\ \\
\textit{Overall rate across three groups (with a derived 3rd group rate)}
}
& \Cell{
\textit{``Janet is collecting the results of Herbert Hoover Elementary School's annual standardized test. 340 out of 500 third-graders passed, along with 40 out of 100 fourth graders. The 400 fifth graders had a pass rate that was twice the fourth grades' pass rate. What is the school's overall pass rate?''\\
\textbf{Answer: 70}}
}
& \Cell{
\textit{``A library tracks on-time returns in three branches. The first branch has 75 on-time returns out of 150 loans, and the second branch has 80 on-time returns out of 400 loans. The third branch has 450 loans with an on-time rate three times the second branch's rate. What is the overall on-time return rate?''\\
\textbf{Answer: 42.5}}
}
& \Cell{
\textit{``First find the rate for the second group: 40 / 100 = 0.4. Then multiply that rate by 2 to find the third group's rate: 0.4 * 2 = 0.8. Then multiply the third group's rate by its size: 0.8 * 400 = 320. Now add the successful cases from each group: 340 + 40 + 320 = 700. Add the sizes of all groups: 500 + 100 + 400 = 1,000. Finally, divide successful cases by total cases and multiply by 100\%: 700 / 1,000 * 100\% = 70\%.''}
}
& \Cell{
\textit{``The first group has rate 340 / 500 = 0.68. The second group has rate 40 / 100 = 0.4. The third group has 2 times the second group's rate, so its rate is 0.4 * 2 = 0.8. The total size is 500 + 100 + 400 = 1,000. The weighted overall rate is (500/1,000) * 0.68 + (100/1,000) * 0.4 + (400/1,000) * 0.8 = 0.7. Converting this to a percent gives 70\%.''}
} \\
\midrule
\Cell{
\textbf{Question group \#3} \\ \\
\textit{Adding a second type to a final fixed ratio}
}
& \Cell{
\textit{``Bob had 7 fish in his ornamental fish pond. 3 were orange, and 4 were white. He bought 17 fish from a mixed tank. After adding them to the pond, he had twice as many orange fish as white fish. How many white fish did Bob buy?''\\
\textbf{Answer: 4}}
}
& \Cell{
\textit{``A laboratory tray holds 54,321 clear tubes and 1,234 amber tubes. Another 44,444 tubes of the two types are placed on the tray. The final number of clear tubes is twice the final number of amber tubes. How many amber tubes were added?''\\
\textbf{Answer: 32099}}
}
& \Cell{
\textit{``The final total is 3 + 4 + 17 = 24. The final total consists of 2 + 1 = 3 equal groups because the first group is 2 times the second group. Each group therefore contains 24 / 3 = 8 items. The number added to the second group is 8 - 4 = 4.''}
}
& \Cell{
\textit{``Let x be the number of items from the second group that were added, so 17 - x items from the first group were added. The final counts are 3 + 17 - x for the first group and 4 + x for the second group. Because the first group is 2 times the second group, 3 + 17 - x = 2(4 + x). Solving this equation gives x = 4, so 4 items from the second group were added.''}
} \\

\midrule\midrule
\rowcolor{gray!0.9} \multicolumn{5}{c}{MATH samples} \\
\Cell{
\textbf{Question group \#1} \\ \\
\textit{Four ordered integers and six pairwise sums}
}
& \Cell{
\textit{``Four distinct integers $a$, $b$, $c$ and $d$ have the property that when added in pairs, the sums 10, 18, 19, 20, 21, and 29 are obtained. What are the four integers in increasing order? (place a comma and then a space between each integer)''\\
\textbf{Answer: 4,6,14,15}}
}
& \Cell{
\textit{``A delivery center dispatches four drones for a test run. Each drone carries a distinct positive integer number of payload units, represented by $a$, $b$, $c$ and $d$ in increasing order. Because individual telemetry is unavailable, only the combined payloads for each pair are recorded: 1323, 2010, 2517, 3158, 3665, and 4352. What are the four payload values in increasing order? (place a comma and then a space between each integer)''\\
\textbf{Answer: 408,915,1602,2750}}
}
& \Cell{
\textit{``Let the integers satisfy $a<b<c<d$. The smallest pair sum is $a+b=10$, and the second-smallest pair sum is $a+c=18$. The largest pair sum is $c+d=29$, and the second-largest pair sum is $b+d=21$. The two unused sums must be $a+d$ and $b+c$. First suppose $a+d=19$ and $b+c=20$. Then $(a+b)+(b+c)-(a+c)=10+20-18=12$, so $2b=12$ and $b=6$. This gives $a=10-6=4$, $c=18-4=14$, and $d=29-14=15$. Next suppose $a+d=20$ and $b+c=19$. Then $(a+b)+(b+c)-(a+c)=10+19-18=11$, so $2b=11$ and $b=5.5$. This case is impossible because $b$ must be an integer. Therefore the four integers are $\boxed{4,6,14,15}$.''}
}
& \Cell{
\textit{``Let the integers satisfy $a<b<c<d$. The smallest pair sum is $a+b=10$, and the second-smallest pair sum is $a+c=18$. Subtracting these two equations gives $c-b=18-10=8$. Since $a<b$ and $a+b=10$, $b$ must be at least $6$. Since $c<d$ and $c+d=29$, $c$ can be at most $14$. But $c=b+8$, so $b+8\leq14$ and $b\leq6$. Therefore $b$ is an integer between $6$ and $6$. Checking these candidates against the remaining pair sums gives $b=6$. Then $c=b+8=14$. From $a+b=10$, we get $a=4$. From $c+d=29$, we get $d=15$. Thus the four integers are $\boxed{4,6,14,15}$.''}
} \\
\midrule
\Cell{
\textbf{Question group \#2} \\ \\
\textit{Extremum of a quadratic}
}
& \Cell{
\textit{``In an equation of the form $k = ax^2 + bx + c$ with $a > 0$, the least possible value of $k$ occurs at $x = -b/(2a)$. In the equation $k = (6x + 12)(x - 8)$, what is the least possible value for $k$?''\\
\textbf{Answer: -150}}
}
& \Cell{
\textit{``A graphic filter assigns an intensity index $k = (-2x + 3)(x - 5)$ to each real setting $x$. What is the greatest possible value of the intensity index?''\\
\textbf{Answer: 6.125}}
}
& \Cell{
\textit{``Let $k=(6x + 12)(x - 8)$. Expanding the product gives $k=6x^2 - 36x - 96$. The coefficient of $x^2$ is $6$. The coefficient of $x$ is $-36$. The vertex formula gives $x=-(-36)/(2\times6)$. Therefore $x=3$. At this value, $x^2=3^2=9$. Substituting into the expanded equation gives $k=6\times9-36\times3-96=\boxed{-150}$.''}
}
& \Cell{
\textit{``Let $k=(6x + 12)(x - 8)$. The first factor is zero when $6x+12=0$. Thus the first root is $x=-2$. The second factor is zero when $x-8=0$. Thus the second root is $x=8$. The vertex lies halfway between the two roots. Therefore $x=((-2)+8)/2=3$. At this value, the first factor is $6\times3+12=30$. The second factor is $3-8=-5$. Multiplying the two factors gives $k=30\times(-5)=\boxed{-150}$.''}
} \\
\midrule
\Cell{
\textbf{Question group \#3} \\ \\
\textit{Circumcircle through the pairwise intersections of three lines}
}
& \Cell{
\textit{``The vertices of a triangle are the points of intersection of the line $y = -x-1$, the line $x=2$, and $y = \frac{1}{5}x+\frac{13}{5}$. Find an equation of the circle passing through all three vertices.''\\
\textbf{Answer: $x^2 + y^2 = 13$}}
}
& \Cell{
\textit{``On a large-scale logistics map with axes $g$ and $t$, three shipping corridors follow $t=5g-91$, $t=84$, and $5g+t=-91$. Their pairwise crossings form a triangular zone. Find an equation of the circle through the three crossings.''\\
\textbf{Answer: $g^2 + t^2 = 8281$}}
}
& \Cell{
\textit{``Write the three given lines as $L_1=x+y+1$, $L_2=x-2$, and $L_3=-x+5y-13$, each equal to $0$. Let $A$, $B$, and $C$ be the intersections of $L_1,L_2$, $L_2,L_3$, and $L_1,L_3$, respectively. Solving $L_1=0$ and $L_2=0$ gives $A=(2,-3)$. Solving $L_2=0$ and $L_3=0$ gives $B=(2,3)$. Solving $L_1=0$ and $L_3=0$ gives $C=(-3,2)$. The perpendicular bisector of $AB$ is $y=0$. The perpendicular bisector of $AC$ is $x-y=0$. The two perpendicular bisectors intersect at $(0,0)$, so this is the center of the circle. The squared radius is $2^2+(-3)^2=13$, so the circle is $\boxed{x^2+y^2=13}$.''}
}
& \Cell{
\textit{``Write the three given lines as $L_1=x+y+1$, $L_2=x-2$, and $L_3=-x+5y-13$, each equal to $0$. Any equation of the form $Q=\alpha L_1L_2+\beta L_2L_3+\gamma L_3L_1=0$ passes through all three pairwise intersections. Expanding gives $L_1L_2=x^{2}+xy-x-2y-2$. Also, $L_2L_3=-x^{2}+5xy-11x-10y+26$. Finally, $L_3L_1=-x^{2}+4xy-14x+5y^{2}-8y-13$. For $Q$ to be a circle, its $xy$ coefficient must be $0$ and its $x^2$ and $y^2$ coefficients must be equal, giving $\alpha+5\beta+4\gamma=0$ and $\alpha-\beta-6\gamma=0$. Choosing $\gamma=3$ gives $\alpha=13$ and $\beta=-5$. Thus $Q=13L_1L_2-5L_2L_3+3L_3L_1=0$. Simplifying this equation gives $\boxed{x^2+y^2=13}$.''}
} \\
\bottomrule[0.12em]
\end{tabularx}
}
\end{adjustbox}
\end{threeparttable}
\end{table*}

\subsection{The Principal Direction ($\S$\ref{sec:principal})} \label{app:principal}

\paragraph{Setup.}
For each reasoning sample, we use GPT-5.6-Luna to generate nine perturbed variants. We then construct two reasoning templates for each group, and instantiate them into CoTs. Finally, we \textbf{manually revise and correct the generated reasoning steps, like format errors, logical errors and hallucinations.} In total, each question group contains 20 samples. The questions differ in scenarios, numbers and entities, but they can be solved correctly by the same two reasoning templates. Examples of the generated questions and reasoning templates are shown in Table~\ref{tab:fullcot}. Full questions are provided in our repository.

\begin{figure}[t]
  \begin{center}
    \centerline{\includegraphics[width=\textwidth]{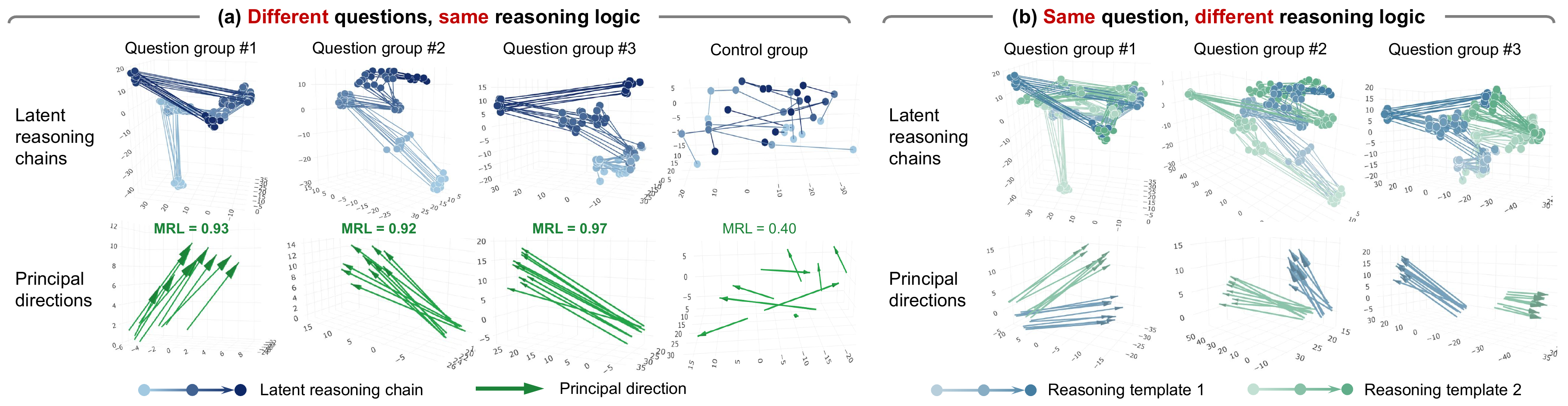}}
    \caption{
\begin{annG}Principal directions can reflect shared reasoning logic\end{annG}
(MATH samples; \smash{\raisebox{-1.5pt}{\includegraphics[scale=0.09]{figures/llama.png}}} Llama 3.1-8B-Instruct). \textbf{(a)} Latent chains and principal directions of question groups with different questions but the same reasoning template. The control group contains 10 random samples from 100 jointly-PCAed questions. \textbf{(b)} Comparison of two latent chain clusters with the same questions but different reasoning templates.
}
    \label{fig:principal2}
  \end{center}
  \vskip -0.25in
\end{figure}

\begin{figure}[t]
  \begin{center}
    \centerline{\includegraphics[width=\textwidth]{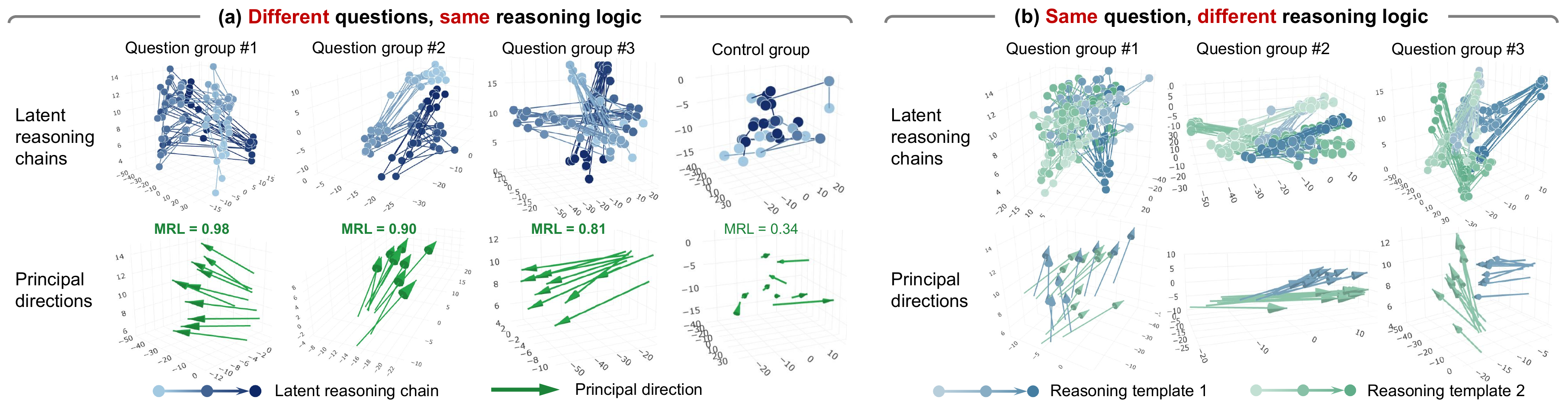}}
    \caption{
\begin{annP}Principal directions can reflect shared reasoning logic
(MATH samples; \smash{\raisebox{-4pt}{\includegraphics[scale=0.08]{figures/qwen.png}}}Qwen 3-8B). \textbf{(a)} Latent chains and principal directions of question groups with different questions but the same reasoning template. \textbf{(b)} Comparison of two latent chain clusters with the same questions but different reasoning templates. For all three groups, the average separation angle of the principal directions is approximately 20 degrees.\end{annP}
}
    \label{fig:principalqwen}
  \end{center}
  \vskip -0.25in
\end{figure}

For a group of latent chains $\{\mathcal Z_i\}$ and their principal directions $\{v_i^\rightarrow\}$, we define the mean resultant length as
\begin{equation}
\operatorname{MRL}=\frac{\left\Vert\sum_i a_i v_i^\rightarrow\right\Vert}{\sum_i a_i}, \quad a_i=\max_t\langle z_{i,t}-\bar z_i,\ v_i^\rightarrow\rangle
\end{equation}
where $a_i$ is the scale of chain $\mathcal Z_i$ along $v_i^\rightarrow$.

\paragraph{Additional visualization results.} 
We also construct question groups from MATH to verify the conclusion on longer and more complex CoTs. 
\begin{annP}Figures~\ref{fig:principal2} and~\ref{fig:principalqwen} shows the latent chains and their principal directions for both \smash{\raisebox{-1.5pt}{\includegraphics[scale=0.09]{figures/llama.png}}} Llama 3.1-8B-Instruct and \smash{\raisebox{-4pt}{\includegraphics[scale=0.08]{figures/qwen.png}}}Qwen 3-8B.\end{annP}
Consistent patterns can be observed: the principal directions are only mildly affected by shallow perturbations, but change clearly with the main reasoning thread. This further supports the connection between the principal direction and the logical form in reasoning.

\begin{annP}
\paragraph{Confounders: filler sentences and numerical errors.} 
Our ``\textit{logical form}'' in the context of mathematical reasoning extends beyond its meaning in formal logic: it includes both the \textit{semantic logic}, \textit{i.e.}, semantic progression of reasoning steps, and the \textit{mathematical logic}, \textit{i.e.}, mathematical and symbolic relations. Therefore, introducing filler sentences that are unrelated to the main reasoning thread may affect the semantic logical form, while numerical errors may affect the mathematical logical form. Filler sentences such as ``\textit{Okay, let's see.}'' and ``\textit{I think that's correct.}'' do not advance a solution, but are also treated as separate reasoning steps~\citep{filler}; they may alter the geometry of a latent chain. Mathematical CoTs may also contain numerical errors or incorrect substitutions~\citep{matherror1,matherror2}; 
they leave the mathematical logical form unchanged and thus are less apparent in the geometric decomposition.
These two confounders motivate us to examine the stability of the geometric decomposition.

\begin{table*}[t]
\centering
\caption{\begin{annP}Controlled perturbations of a mathematical CoT. Introduced filler sentences and numerical errors are marked in colors.\end{annP}}
\fontsize{7pt}{8.5pt}\selectfont
\label{tab:confounder}
\begin{adjustbox}{width=\textwidth,center}
\begin{tabularx}{\textwidth}{@{}lX@{}}
\toprule
Question & \textit{``Janet is collecting the results of Herbert Hoover Elementary School's annual standardized test. 340 out of 500 third-graders passed, along with 40 out of 100 fourth graders. The 400 fifth graders had a pass rate that was twice the fourth grades' pass rate. What is the school's overall pass rate?''
} \\
\midrule
Reference CoT & \Cell{
\textit{``First find the rate for the second group: \(40/100=0.4\). Then multiply that rate by 2 to find the third group's rate: \(0.4\times2=0.8\). Then multiply the third group's rate by its size: \(0.8\times400=320\). Now add the successful cases from each group: \(340+40+320=700\). Add the sizes of all groups: \(500+100+400=1{,}000\). Finally, divide successful cases by total cases and multiply by \(100\%\): \(700/1{,}000\times100\%=70\%\).'' \\ \textbf{Answer: 70(\%)}\textcolor{Green}{\faCheck}}} \\
\midrule
Filler sentence \#1 & 
\textit{``\textcolor{Brown}{\textbf{Okay, let's see.}} First find the rate for the second group...''} \\
Filler sentence \#2 & 
\textit{``...multiply the third group's rate by its size: \(0.8\times400=320\). \textcolor{Brown}{\textbf{And the first part is solved.}} Now add the successful cases from each group: ...''} \\
Filler sentence \#3 & 
\textit{``...divide successful cases by total cases and multiply by \(100\%\): \(700/1{,}000\times100\%=70\%\). \textcolor{Brown}{\textbf{I think that's correct.}}''} \\
\midrule
Numerical error \#1 & 
\textit{``...Then multiply that rate by 2 to find the third group's rate: \(0.4\times2=\) \textcolor{Red}{\(1.2\). Then multiply the third group's rate by its size: \(1.2\times400=480\)...}'' \ 
\textbf{Answer: 86(\%)}\textcolor{Red}{\faTimes}}
 \\
Numerical error \#2 & 
\textit{``First find the rate for the second group: \(40/100=\) \textcolor{Red}{\(4\). Then multiply that rate by 2 to find the third group's rate: \(4\times2=8\)...}'' \ 
\textbf{Answer: 358(\%)}\textcolor{Red}{\faTimes}}
 \\
Numerical error \#3 & 
\textit{``
...Add the sizes of all groups: \textcolor{Red}{\(340+100+400=840\). Finally, divide successful cases by total cases and multiply by \(100\%\): \(700/840\times100\%=83.3\%\).}'' \ 
\textbf{Answer: 83.3(\%)}\textcolor{Red}{\faTimes}}
\\
\bottomrule
\end{tabularx}
\end{adjustbox}
\end{table*}

\begin{figure}[t]
  \begin{center}
    \centerline{\includegraphics[width=\textwidth]{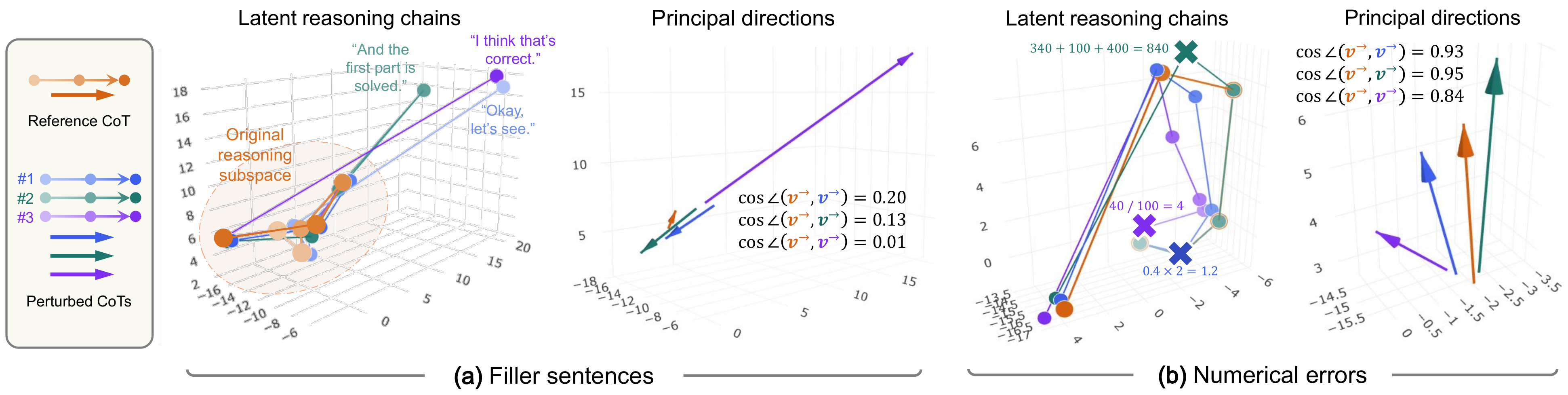}}
    \caption{
\begin{annP}Latent reasoning chains and principal directions of perturbed CoTs (\smash{\raisebox{-1.5pt}{\includegraphics[scale=0.09]{figures/llama.png}}} Llama 3.1-8B-Instruct).
\textbf{(a)} The three filler reasoning steps become outliers relative to the original reasoning subspace and substantially shift the principal directions. Their cosine similarities to the reference principal direction are at most $0.20$. \textbf{(b)} Although numerical errors may move the latent states away from their corresponding reference states, subsequent states still tend to follow the reference latent chain. The perturbed principal directions remain highly similar to the reference direction, with cosine similarities at least 0.84.\end{annP}
}
    \label{fig:confounder}
  \end{center}
  \vskip -0.35in
\end{figure}

For one mathematical question, we construct three CoTs by inserting a filler sentence at the beginning, middle or end of the reference CoT. We construct another three by introducing a numerical error at different steps and propagating its result through subsequent calculations. Table~\ref{tab:confounder} shows the perturbations. We compare their latent chains and principal directions with those of the reference CoT in Figure~\ref{fig:confounder}: (1) the filler reasoning steps differ semantically from the mathematical reasoning steps, and their states lie far from the reference chain. Inserting even one filler sentence can substantially extend the chain and shift its principal direction. (2) Numerical errors displace the affected state or several nearby states, but the latent chains still largely follow the reference trajectory under the same reasoning logic, resulting in inapparent principal direction shifts. This case study motivates using both concise and correct CoTs as supervision signals for our geometric decomposition objective.
\end{annP}

\subsection{The Orthogonal Subspace ($\S$\ref{sec:orthogonal})} \label{app:orthogonal}

\paragraph{Setup.}
We conduct the experiment using the reasoning CoT provided by ReasonOps~\citep{reasonops}. They are generated by different models and sizes, including Qwen3, Claude-4.5, Kimi-K2.5 and more. See Table~4 in~\cite{reasonops} for details.

We define the reported orthogonal displacement as
\begin{equation}
\Vert \Delta_k^\perp \Vert
=
\Vert \Delta_k-(\Delta_k^\top v^\rightarrow)v^\rightarrow \Vert
\end{equation}
where $\Delta_k = z_{k+1}-z_k$ is the difference of two adjacent latent states and $v^{\rightarrow}$ is the principal direction vector. Note that this is a local step-level measure; it does not fully describe the global orthogonal subspace, but it provides a simple way to interpret the connection between semantic logic and reasoning geometry.

\begin{figure}[t]
  \begin{center}
\centerline{\includegraphics[width=0.98\textwidth]{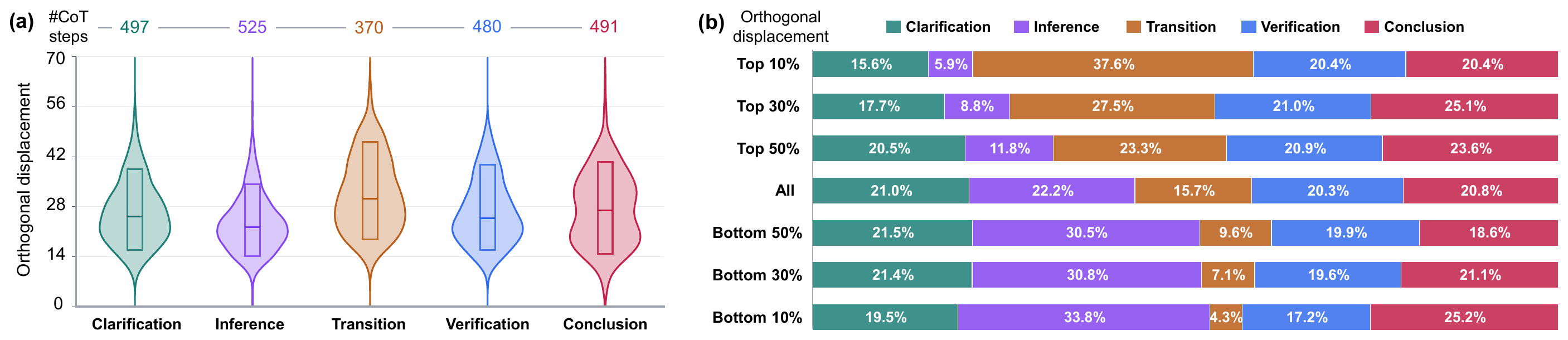}}
    \caption{\begin{annG}Different semantic logic types have different orthogonal displacement\end{annG} (MATH; \smash{\raisebox{-4pt}{\includegraphics[scale=0.08]{figures/qwen.png}}}Qwen 3-8B). \textbf{(a)} Distribution of orthogonal displacement grouped by logical pivots. \textbf{(b)} \begin{annG}A closer look:\end{annG} proportion of pivots among reasoning steps with different levels of orthogonal displacement. \begin{annG}From the top 10\% to the bottom 10\%, transition pivots decrease from 37.6\% to 4.3\%, while inference pivots increase from 5.9\% to 33.8\%.\end{annG}}
    \label{fig:orthogonal2}
  \end{center}
  \vskip -0.25in
\end{figure}

\paragraph{Additional results.}
Figure~\ref{fig:orthogonal2} shows the same statistics using the latent space of \smash{\raisebox{-4pt}{\includegraphics[scale=0.08]{figures/qwen.png}}}Qwen3-8B. The result is consistent with the main figure: \textbf{transitions} and \textbf{inferences} have the strongest and weakest orthogonal displacement, respectively.

\subsection{Why Can't We Only Align Answer Anchors?} \label{app:anchor}

Answer distillation aligns the hidden representations of the predicted and the ground-truth answer anchor in the answer space. However, as discussed in $\S$\ref{sec:orm}, it gives little direct guidance to the reasoning space, and intermediate states can crowd near an ``ideal $\texttt{<CoT-Exit>}$''. With a fixed number of latent forward passes, this exit can be understood as an uninformative conclusion state: once the latent chain reaches this state, the model tends to leave the reasoning space and move toward the answer space. It does not necessarily mean that the chain has reached the correct answer anchor, as \textbf{the distance between predicted and ground-truth answer anchors does not reliably distinguish correct and wrong answers}. 

\begin{figure}[t]
  \begin{center}
    \centerline{\includegraphics[width=\textwidth]{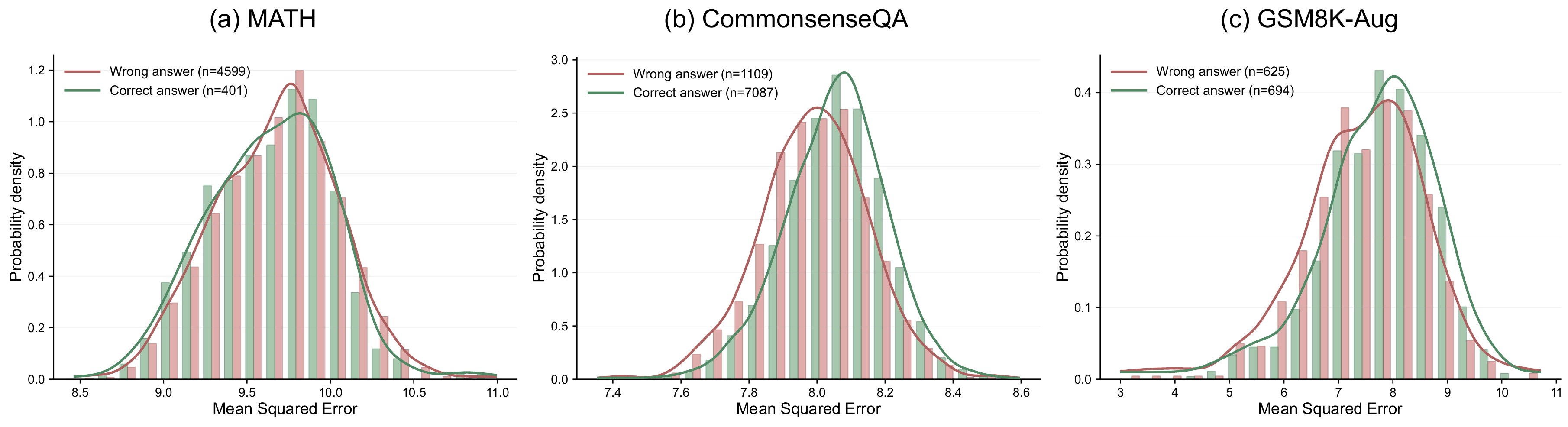}}
    \caption{
Probability distribution of the Mean Squared Error between the predicted and the ground-truth answer anchor (\smash{\raisebox{-1.5pt}{\includegraphics[scale=0.09]{figures/llama.png}}} Llama 3.2-1B-Instruct trained with Latent-LM + answer distillation). The relative offsets of correct and wrong answer bars do not affect the distribution curves.
}
    \label{fig:answerdist}
  \end{center}
  \vskip -0.25in
\end{figure}

To inspect this issue, we compare the Mean Squared Error (MSE) between the predicted answer anchor and the ground-truth answer anchor for correct and wrong predictions, from the model trained with Latent-LM + answer distillation~\citep{codi}. 
As shown in Figure~\ref{fig:answerdist}, correct predictions do not always have a clearly smaller anchor MSE than wrong predictions; in some cases, their distributions even shift toward larger values. This indicates that it is still possible to obtain the correct answer even if the anchor latent states are not perfectly aligned. We suggest that one source of this ambiguity is the difference of context between language reasoning and latent reasoning. 
Therefore, despite that outcome-rewarding objectives align states in the answer space, preserving the reasoning information remains crucial for obtaining the correct answer, especially on complex problems.

\section{Additional Experiment Results} \label{app:experiment}

\subsection{Experiment Setup} \label{app:setup}

\paragraph{Datasets.}
MATH~\citep{math} is a competition-level mathematical reasoning benchmark with multi-step problems and full step-by-step solutions across several mathematical subjects. We keep samples with fewer than 2,048 total tokens. NuminaMath-CoT~\citep{numinamath} is a large collection of CoT-formatted mathematical solutions built from sources including AoPS forum problems, AMC/AIME, Chinese K-12 exercises, GSM8K, MATH, olympiad problems, OrcaMath and synthetic math subsets. We only use its first $10\%$ subset to train the models, and proof-style questions are filtered during evaluation. CommonsenseQA~\citep{commonsenseqa} is a multiple-choice commonsense reasoning benchmark built from conceptual relations, and we use the CoT annotations provided by CODI~\citep{codi}. We also evaluate on grade-school-level mathematical reasoning datasets GSM8K-Aug~\citep{gsm8k,icotkd} and GSM8K-Hard~\citep{gsm8khard}. We keep samples with fewer than 200 total tokens following CODI~\citep{codi}. We provide the statistics of all datasets in Table~\ref{tab:data}.

\begin{table*}[t]
\centering
\caption{Statistics of datasets.}
\label{tab:data}
\begin{threeparttable}
\begin{adjustbox}{width=\textwidth,center}
\begin{tabular}{llcrrlrrl}
\toprule[0.12em]
\multirow{2}{*}{Dataset} & \multirow{2}{*}{Category} & \multirow{2}{*}{Usage} & \multicolumn{2}{c}{\#Questions} & \multirow{2}{*}{CoT type} & \multicolumn{2}{c}{Avg. \#CoT tokens} & \multirow{2}{*}{Answer type} \\
\cmidrule(){4-5} \cmidrule(){7-8}
& & & \multicolumn{1}{c}{Train} & \multicolumn{1}{c}{Test} & & \multicolumn{1}{c}{Train} & \multicolumn{1}{c}{Test} & \\
\midrule
GSM8K-Aug & Mathematical reasoning & Train / Test & 385,620 & 1,319 & Augmented CoT & 20.49 & 24.93 & Numerical \\
GSM8K-Hard & Mathematical reasoning & Test & -- & 1,319 & -- & -- & -- & Numerical \\
MATH & Mathematical reasoning & Train / Test & 7,000 & 5,000 & Human-labeled CoT & 218.76 & 206.11 & Numerical, formula \& choice \\
NuminaMath-CoT ($10\%$) & Mathematical reasoning & Train / Test & 65,315 & 78 & Human-labeled CoT & 311.98 & 305.28 & Numerical, formula \& choice \\
CommonsenseQA-CoT & Commonsense logical reasoning & Train / Test & 8,196 & 1,221 & Generated CoT & 84.00 & -- & Choice \\
\bottomrule[0.12em]
\end{tabular}
\end{adjustbox}
\end{threeparttable}
\end{table*}

\begin{table}[t]
\caption{Hyperparameters in our quantitative experiments.}
\vskip -0.1in
\label{tab:hyperparameter}
\begin{center}
\begin{small}
\begin{threeparttable}
\begin{adjustbox}{width=\textwidth,center}
\begin{tabular}{lcccc}
\toprule[1.2pt]
 & \makecell[c]{\smash{\raisebox{-1.5pt}{\includegraphics[scale=0.09]{figures/llama.png}}} \texttt{Llama 3.2-1B}\\\texttt{-Instruct}} & \makecell[c]{\smash{\raisebox{-1.5pt}{\includegraphics[scale=0.09]{figures/llama.png}}} \texttt{Llama 3.1-8B}\\\texttt{-Instruct}} & \smash{\raisebox{-4pt}{\includegraphics[scale=0.08]{figures/qwen.png}}}\texttt{Qwen 3-0.6B} & \smash{\raisebox{-4pt}{\includegraphics[scale=0.08]{figures/qwen.png}}}\texttt{Qwen 3-8B} \\
\midrule
Training epochs\tnote{*} & 10 & 6 & 10 & 6 \\
Training batch size & 8 & 1 & 4 & 1 \\
Gradient accumulation step & 4 & 8 & 8 & 8 \\
Training batch size (GSM8K-Aug) & 32 & 8 & 32 & 8 \\
Gradient accumulation step (GSM8K-Aug) & 2 & 2 & 2 & 2 \\
Learning rate & 8e-4 & 1e-4 & 8e-4 & 1e-4 \\
Weight decay & 0.1 & 0.1 & 0.1 & 0.1 \\
Precision & BF16 & BF16 & BF16 & BF16 \\
LoRA rank & 128 & 128 & 128 & 128 \\
LoRA $\alpha$ & 32 & 32 & 32 & 32 \\
MLP projector dimension & 2,048 & 4,096 & 1,024 & 4,096 \\
Warm-up ratio for $\mathcal{L}_{\mathrm{Latent\text{-}LM}}$ & 0.03 & 0.03 & 0.03 & 0.03 \\
Warm-up ratio for $\mathcal{L}_{\mathrm{GD}}$ & 0.03 & 0.03 & 0.03 & 0.03 \\
Coefficient for $\mathcal{L}_{\mathrm{Latent\text{-}LM}}$ ($\alpha$) & 1.0 & 1.0 & 1.0 & 1.0 \\
Coefficient for $\mathcal{L}_{\mathrm{GD}}$ ($\beta$) & 0.1 & 0.01 & 0.01 & 0.05 \\
$\varepsilon_1$ & 1e-8 & 1e-8 & 1e-8 & 1e-8 \\
$\varepsilon_2$ & 1e-8 & 1e-8 & 1e-8 & 1e-8 \\
\bottomrule[1.2pt]
\end{tabular}
\end{adjustbox}
\begin{tablenotes}
\footnotesize
\item[*] We train all models for 3 epochs on CommonsenseQA-CoT.
\vspace{-0.3em}
\end{tablenotes}
\end{threeparttable}
\end{small}
\end{center}
\end{table}

\begin{annB}
\paragraph{CoT-SFT setup.} 
For CoT-SFT, we use the same training setup as the latent reasoning methods, including the number of training epochs and the learning rate. At test time, we use the prompt ``\textit{Let's think step by step.}\texttt{\textbackslash n}\textit{Then write the final answer in the exact form: The answer is:} \texttt{<Answer>}'' to elicit reasoning, along with deterministic greedy decoding. For \smash{\raisebox{-1.5pt}{\includegraphics[scale=0.08]{figures/llama.png}}}Llama models, we construct the input by directly concatenating the text. For \smash{\raisebox{-4pt}{\includegraphics[scale=0.08]{figures/qwen.png}}}Qwen models, we use non-thinking mode to align with the latent reasoning setting, along with Chat Markup Language, empty \texttt{<think>} tags and the \texttt{\textbackslash boxed\{\}} answer marker extractor to match the official implementation~\citep{qwen3}.
\end{annB}

\paragraph{Hyperparameters.} 
Table~\ref{tab:hyperparameter} lists the training hyperparameters. It is noteworthy that, except for the coefficient of $\mathcal L_{\mathrm{GD}}$, \textbf{we do not search over any hyperparameters}.

\paragraph{Hardware and Implementation.} 
Experiments are run on up to 8$\times$ 80GB NVIDIA H100 GPUs. For long-CoT datasets such as MATH and NuminaMath-CoT, we use the DeepSpeed implementation of ZeRO-3~\citep{zero}, which partitions model parameters, gradients and optimizer states across GPUs to reduce per-GPU memory usage. 

\begin{table*}[t]
\centering
\caption{Results on GSM8K-Aug. Best latent reasoning results are in \textbf{bold}. ``OOM'' stands for out-of-memory on 8$\times$ 80 GB GPUs.}
\label{tab:gsm8k}
\begin{threeparttable}
\begin{adjustbox}{width=\textwidth,center}
\begin{tabular}{lrcrrcrrcr}
\toprule[0.12em]
& \multicolumn{3}{c}{\smash{\raisebox{-1.5pt}{\includegraphics[scale=0.09]{figures/llama.png}}} \texttt{Llama 3.2-1B-Instruct}} & \multicolumn{3}{c}{\smash{\raisebox{-1.5pt}{\includegraphics[scale=0.09]{figures/llama.png}}} \texttt{Llama 3.1-8B-Instruct}} & \multicolumn{3}{c}{\smash{\raisebox{-4pt}{\includegraphics[scale=0.08]{figures/qwen.png}}}\texttt{Qwen 3-8B}} \\
& Pass@1$\uparrow$ & Avg. \#\{T\}$\downarrow$ & EFF$\uparrow$ & Pass@1$\uparrow$ & Avg. \#\{T\}$\downarrow$ & EFF$\uparrow$ & Pass@1$\uparrow$ & Avg. \#\{T\}$\downarrow$ & EFF$\uparrow$ \\
\midrule
CoT-SFT & $47.38$ & $15.8$ & $3.00$ & $61.33$ & $14.8$ & $4.14$ & $81.65$ & $152.7$ & $0.53$ \\
\midrule
Latent-LM & $35.56$ & $6$ & $5.93$ & $43.59$ & $6$ & $7.26$ & $44.73$ & $6$ & $7.46$ \\
\quad + answer distill \citep{codi} & $52.62$ & $6$ & $8.77$ & $58.98$ & $6$ & $9.83$ & $62.09$ & $6$ & $10.35$ \\
\quad + answer distill + step decode \citep{simcot} & $51.63$ & $6$ & $8.60$ & OOM & -- & -- & OOM & -- & -- \\
\rowcolor{SkyBlue!15}
\quad + $\mathcal{L}_{\mathrm{GD}}$ \eqref{eq:gdkl} & $34.57$ & $6$ & $5.76$ & $44.50$ & $6$ & $7.42$ & $50.79$ & $6$ & $8.46$ \\
\rowcolor{SkyBlue!15}
\quad + answer distill + principal $\mathcal{L}^{\rightarrow}$ 
\eqref{eq:principal} & $53.60$ & $6$ & $8.93$ & $60.12$ & $6$ & $10.02$ & $60.12$ & $6$ & $10.02$ \\
\rowcolor{SkyBlue!15}
\quad + answer distill + orthogonal $\mathcal{L}^{\perp}$ \eqref{eq:orthogonal} & $54.66$ & $6$ & $9.11$ & $59.06$ & $6$ & $9.84$ & $48.07$ & $6$ & $8.01$ \\
\rowcolor{SkyBlue!30}
\quad + answer distill + $\mathcal{L}_{\mathrm{GD}}$ \eqref{eq:gdkl} & $\mathbf{55.65}$ & $6$ & $\mathbf{9.28}$ & $\mathbf{62.77}$ & $6$ & $\mathbf{10.46}$ & $\mathbf{64.25}$ & $6$ & $\mathbf{10.71}$ \\
\bottomrule[0.12em]
\end{tabular}
\end{adjustbox}
\end{threeparttable}

\vspace{1.5em}

\centering
\caption{Pass@1 on GSM8K-Hard (trained on GSM8K-Aug with 6 latent states). Best latent reasoning results are in \textbf{bold}. ``OOM'' stands for out-of-memory on 8$\times$ 80 GB GPUs.}
\label{tab:gsmhard}
\begin{threeparttable}
\begin{adjustbox}{width=\textwidth,center}
\begin{tabular}{lrrr}
\toprule[0.12em]
\multicolumn{1}{c}{} & \smash{\raisebox{-1.5pt}{\includegraphics[scale=0.09]{figures/llama.png}}} \texttt{Llama 3.2-1B-Instruct} & \smash{\raisebox{-1.5pt}{\includegraphics[scale=0.09]{figures/llama.png}}} \texttt{Llama 3.1-8B-Instruct} & \smash{\raisebox{-4pt}{\includegraphics[scale=0.08]{figures/qwen.png}}}\texttt{Qwen 3-8B} \\
\midrule
CoT-SFT & $9.40$ & $17.74$ & $46.93$ \\
\midrule
Latent-LM & $8.42$ & $11.30$ & $18.06$ \\
\quad + answer distill \citep{codi} & $12.66$ & $13.87$ & $\mathbf{21.00}$ \\
\quad + answer distill + step decode \citep{simcot} & $11.90$ & OOM & OOM \\
\rowcolor{SkyBlue!15}
\quad + answer distill + principal $\mathcal{L}^{\rightarrow}$ \eqref{eq:principal} & $\mathbf{12.89}$ & $15.31$ & $20.43$ \\
\rowcolor{SkyBlue!15}
\quad + answer distill + orthogonal $\mathcal{L}^{\perp}$ \eqref{eq:orthogonal} & $12.74$ & $15.16$ & $18.95$ \\
\rowcolor{SkyBlue!30}
\quad + answer distill + $\mathcal{L}_{\mathrm{GD}}$ \eqref{eq:gdkl} & $\mathbf{12.89}$ & $\mathbf{16.76}$ & $\mathbf{21.00}$ \\

\bottomrule[0.12em]
\end{tabular}
\end{adjustbox}
\end{threeparttable}
\end{table*}

\subsection{Results on GSM8K} \label{app:gsm8k}

Tables~\ref{tab:gsm8k} and~\ref{tab:gsmhard} report quantitative results trained on GSM8K-Aug and evaluated on GSM8K-Aug and GSM8K-Hard, respectively. 
Unlike our results in Table~\ref{tab:main}, Latent-LM with only $\mathcal{L}_{\mathrm{GD}}$ performs worse than with outcome-rewarding objectives. We attribute this to two factors. First, the training set of GSM8K has only $K=2.6$ reasoning steps on average, leaving $\mathcal{L}_{\mathrm{GD}}$ skipped on many short samples as the orthogonal subspace is only defined on chains with $r \ge 2$, \textit{i.e.,} $K \ge 3$. Second, GSM8K-Aug compresses semantic logic in language CoT and only keeps arithmetic expressions, further limiting the ability of the proposed method to capture reasoning logic. 
Despite the two limitation factors, they mainly affect short, simple samples. With the compensation of answer distillation, $\mathcal{L}_{\mathrm{GD}}$ remains effective on longer and more complex samples. This complementarity explains why their combination achieves the best Pass@1. The out-of-distribution results on GSM8K-Hard support the same conclusion.

\begin{table*}[t]
\centering
\caption{\begin{annG}PCCoT results on MATH. Best results are in \textbf{bold}.\end{annG}}
\label{tab:pccot}
\begin{adjustbox}{width=\textwidth,center}
\begin{tabular}{l*{6}{>{\hspace*{0.6em}}l<{\hspace*{-0.6em}}}}
\toprule
& \multicolumn{2}{c}{\smash{\raisebox{-1.5pt}{\includegraphics[scale=0.09]{figures/llama.png}}} \texttt{Llama 3.2-1B-Instruct}}
& \multicolumn{2}{c}{\smash{\raisebox{-1.5pt}{\includegraphics[scale=0.09]{figures/llama.png}}} \texttt{Llama 3.1-8B-Instruct}}
& \multicolumn{2}{c}{\smash{\raisebox{-4pt}{\includegraphics[scale=0.08]{figures/qwen.png}}}\texttt{Qwen 3-8B}} \\
\cmidrule(lr){2-3}\cmidrule(lr){4-5}\cmidrule(lr){6-7}
& Pass@1$\uparrow$ & EFF$\uparrow$ & Pass@1$\uparrow$ & EFF$\uparrow$ & Pass@1$\uparrow$ & EFF$\uparrow$ \\
\midrule
PCCoT + answer distill
& $7.70$ & $0.32$ & $14.04$ & $0.58$ & $26.24$ & $1.09$ \\
\rowcolor{SkyBlue!30}
PCCoT + $\mathcal{L}_{\mathrm{GD}}$
& $\mathbf{9.86}$ (\textcolor{Green}{$\uparrow 2.16$}) & $\mathbf{0.41}$ (\textcolor{Green}{$\uparrow 0.09$})
& $\mathbf{15.74}$ (\textcolor{Green}{$\uparrow 1.70$}) & $\mathbf{0.66}$ (\textcolor{Green}{$\uparrow 0.08$})
& $\mathbf{27.30}$ (\textcolor{Green}{$\uparrow 1.06$}) & $\mathbf{1.14}$ (\textcolor{Green}{$\uparrow 0.05$}) \\
\bottomrule
\end{tabular}
\end{adjustbox}
\end{table*}

\begin{figure}[t]
  \begin{center}
    \centerline{\includegraphics[width=0.94\textwidth]{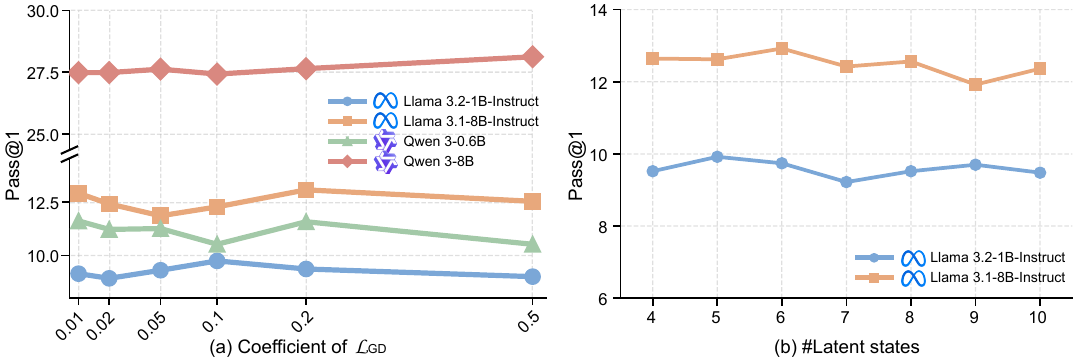}}
    \caption{
Parameter analyses on MATH. \textbf{(a)} Effect of $\beta$: coefficient of $\mathcal{L}_{\mathrm{GD}}$. \textbf{(b)} Effect of the number of latent states.
}
    \label{fig:ablation}
  \end{center}
  \vskip -0.25in
\end{figure}

\begin{annG}
\subsection{Results on PCCoT}
\label{app:pccot}

PCCoT~\citep{pccot} is a self-distillation-based latent reasoning model that uses Jacobi iteration to update all latent states in parallel at each iteration, reducing the number of sequential forward passes required for latent reasoning.

As PCCoT is fully compatible with our geometric decomposition objective, we apply $\mathcal{L}_{\mathrm{GD}}$ to PCCoT to explore its effectiveness in parallel latent reasoning. Following PCCoT's implementation details, we do not use a projection MLP and use the Smooth-L1 loss for answer distillation. We use 24 latent states and 3 extra Jacobi iterations for both settings. Table~\ref{tab:pccot} shows that adding $\mathcal{L}_{\mathrm{GD}}$ improves Pass@1 and EFF on all three models. This indicates our proposed objective also works well with parallel latent updates, improving reasoning performance while retaining low inference overhead for much longer reasoning chains.
\end{annG}

\subsection{Parameter Analyses} \label{app:visual}

Figure~\ref{fig:ablation}(a) shows the effect of the coefficient of $\mathcal{L}_{\mathrm{GD}}$ to $\mathcal{L}_{\mathrm{Latent\text{-}LM}}$. Pass@1 remains largely stable as the coefficient increases, and \smash{\raisebox{-4pt}{\includegraphics[scale=0.08]{figures/qwen.png}}}Qwen 3-8B also shows a small gain. This indicates that $\mathcal{L}_{\mathrm{GD}}$ has little effect on the training stability of latent SFT. Together with Figure~\ref{fig:chaincompfull2} below, we find that even a coefficient as small as $0.01$ can align the principal direction and expand the orthogonal subspace pretty well. 
Figure~\ref{fig:ablation}(b) shows the effect of latent chain length. Consistent with~\cite{codi,simcot}, a longer latent chain does not necessarily yield better reasoning performance. This does not mean that latent reasoning is limited to simple, short reasoning tasks; from the superposition theory~\citep{superposition,superpositionemergence}, it prefers to generate more informative latent states rather than extending the latent chain for more efficient complex reasoning.

\begin{figure}[t]
  \begin{center}\centerline{\includegraphics[width=0.9\textwidth]{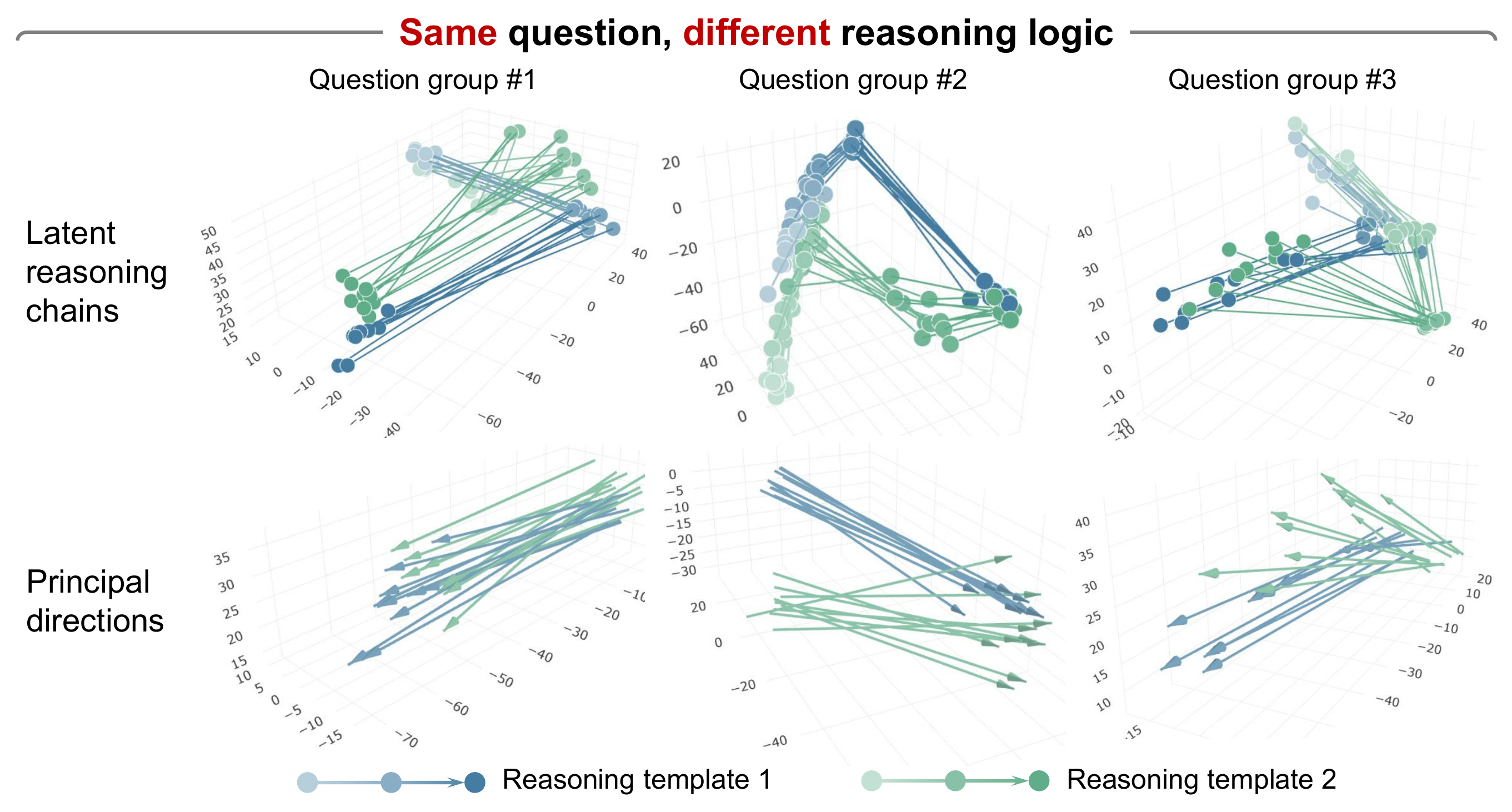}}
    \caption{
\begin{annP}Figure~\ref{fig:principal2}(b) under the last token setting: comparison of two latent chain clusters with the same questions but different reasoning templates (MATH samples; \smash{\raisebox{-1.5pt}{\includegraphics[scale=0.09]{figures/llama.png}}} Llama 3.1-8B-Instruct).
Compared to the mean pooling setting in Figure~\ref{fig:principal2}(b), the separation of two principal-direction clusters becomes less distinguishable.\end{annP}
}
    \label{fig:principallast}
  \end{center}
  \vskip -0.35in
\end{figure}

\begin{annP}

\begin{wrapfigure}[7]{r}{0.67\textwidth}
\centering
\vspace{-1.5em}
\captionof{table}{\begin{annP}Pass@1 on MATH series under two settings for the latent states of a reasoning step: mean pooling (MP) and last token (LT).\end{annP}}
\label{tab:lasttoken}
\adjustbox{max width=\linewidth}{
\begin{tabular}{lcccc}
\toprule[1.2pt]
& \multicolumn{2}{c}{\smash{\raisebox{-1.5pt}{\includegraphics[scale=0.09]{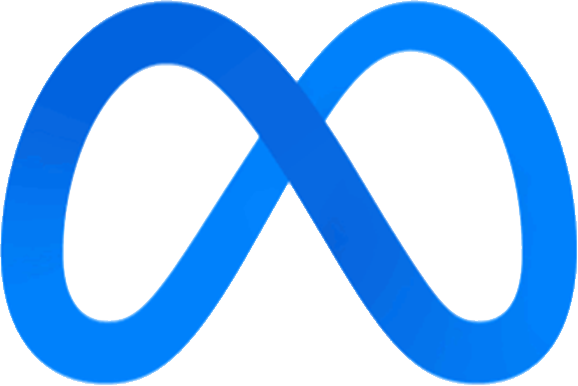}}} \texttt{3.2-1B-Instruct}}
& \multicolumn{2}{c}{\smash{\raisebox{-1.5pt}{\includegraphics[scale=0.09]{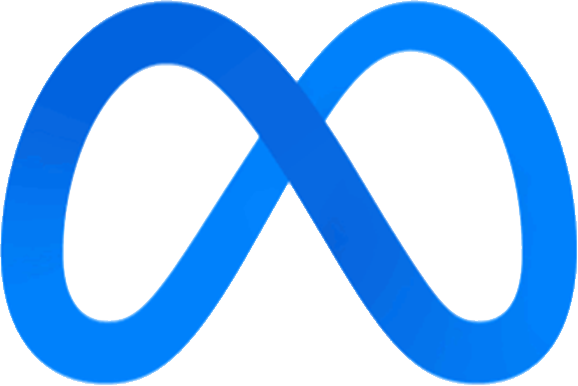}}} \texttt{3.1-8B-Instruct}} \\
\cmidrule(lr){2-3}\cmidrule(lr){4-5}
& \makecell[c]{MP} & \makecell[c]{LT} & \makecell[c]{MP} & \makecell[c]{LT} \\
\midrule
Latent-LM + answer distill
& $8.02$ & $7.58$ (\textcolor{Red}{$\downarrow 0.44$}) & $\ \ 6.40$ & $\ \ 6.20$ (\textcolor{Red}{$\downarrow 0.20$}) \\
\rowcolor{SkyBlue!30}
Latent-LM + $\mathcal{L}_{\mathrm{GD}}$
& $9.74$ & $9.44$ (\textcolor{Red}{$\downarrow 0.30$}) & $12.92$ & $12.58$ (\textcolor{Red}{$\downarrow 0.34$}) \\
\bottomrule[1.2pt]
\end{tabular}
}
\end{wrapfigure}
\subsection{Latent States of a Reasoning Step: Mean Pooling vs. Last Token}

We follow~\cite{rema,reasonscaffold,georeason} and get the latent state of a reasoning step by mean-pooling the hidden states of all tokens in a sentence. Another choice is to use the latent state of the last token in a sentence~\citep{lasttoken1}. We compare how the two settings affect the principal direction in our decomposition and the performance of latent reasoning models. 

Table~\ref{tab:lasttoken} reports the accuracy on MATH. The last token setting performs worse in all four settings, with Pass@1 drops ranging from 0.20 to 0.44. To examine the reason in reasoning geometry, we repeat the experiment in Figure~\ref{fig:principal2}(b) using the last token setting, shown in Figure~\ref{fig:principallast}. Compared to Figure~\ref{fig:principal2}(b), the two reasoning templates in general produce less distinguishable latent chains and principal-direction clusters after PCA. One possible explanation is that mean pooling obtains a more enriched representation by covering all tokens of a reasoning step~\citep{rema}. Last token only reads from a single token position, which is less effective at distinguishing information within a reasoning step and can also be more sensitive to punctuation. This can lead to both the weaker principal direction separation and the lower accuracy.
\end{annP}

\begin{figure}[p]
  \centering
    \centerline{\includegraphics[width=0.98\textwidth]{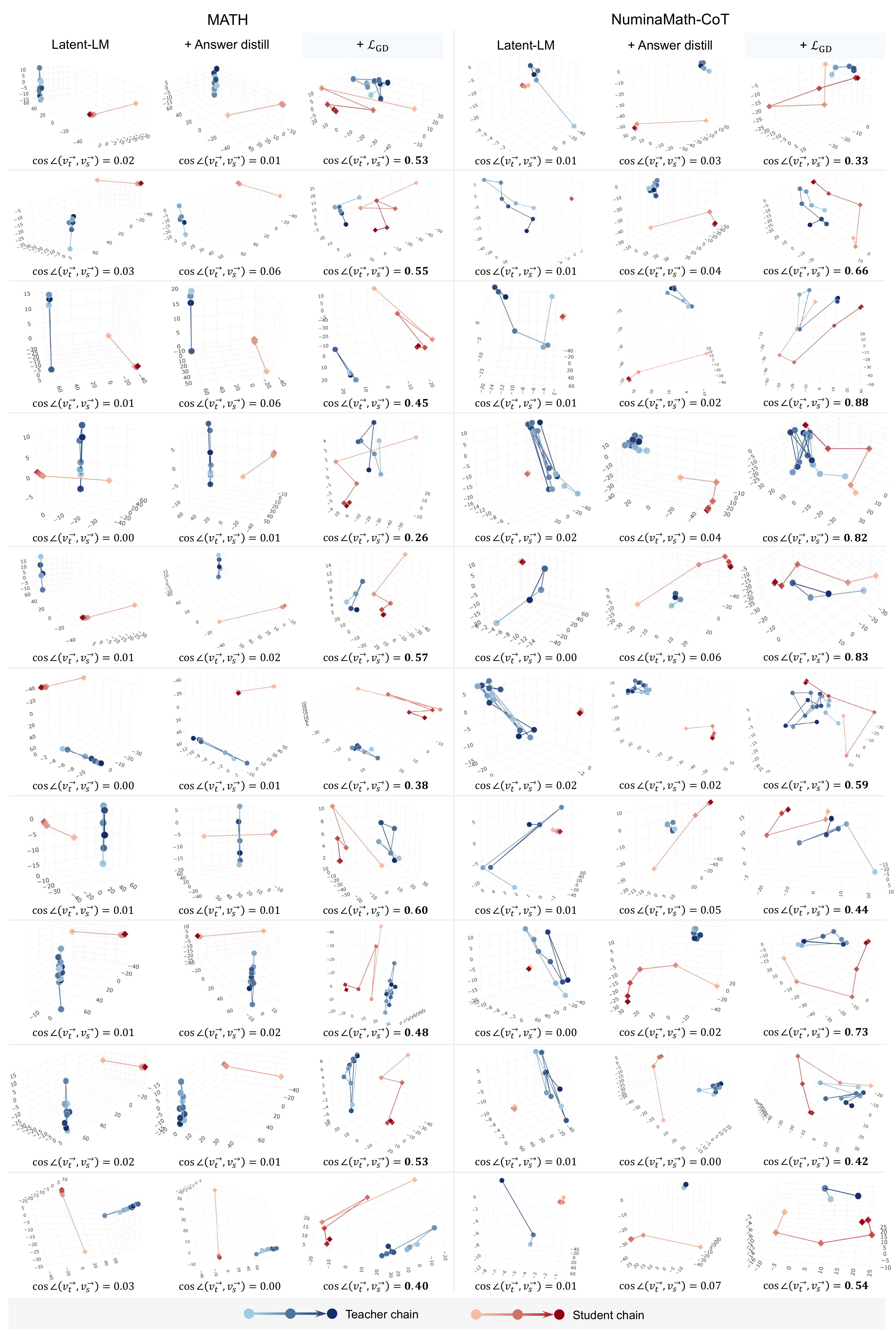}}
    \caption{
Visualization of latent reasoning spaces (\smash{\raisebox{-1.5pt}{\includegraphics[scale=0.09]{figures/llama.png}}} Llama 3.2-1B-Instruct). $\cos \angle(v_t^{\rightarrow}, v_s^{\rightarrow})$ denotes the absolute cosine similarity between the teacher and student principal directions. 
    }
    \label{fig:chaincompfull1}
\end{figure}

\begin{figure}[p]
  \centering
    \centerline{\includegraphics[width=0.98\textwidth]{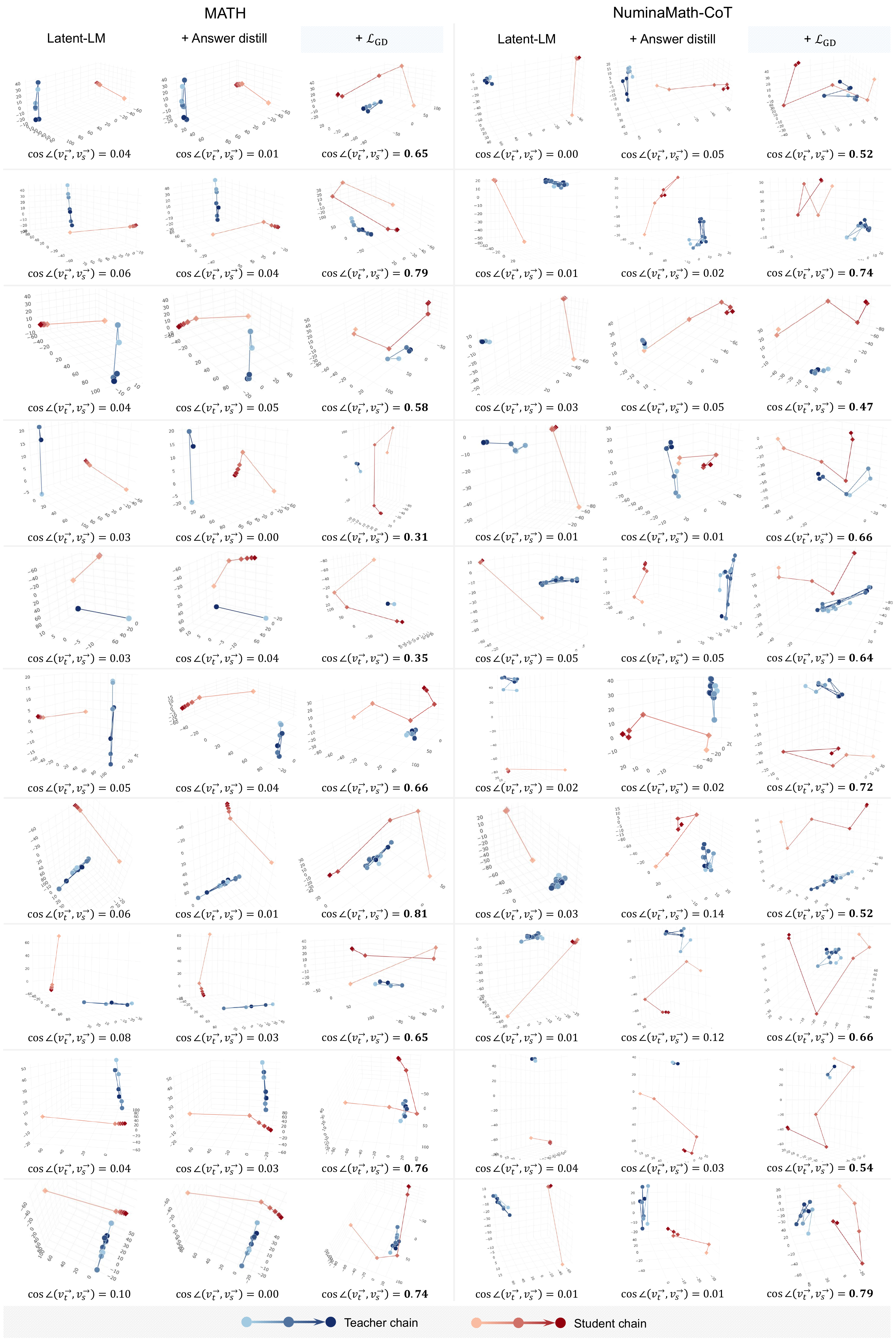}}
    \caption{
Visualization of latent reasoning spaces (\smash{\raisebox{-1.5pt}{\includegraphics[scale=0.09]{figures/llama.png}}} Llama 3.1-8B-Instruct). $\cos \angle(v_t^{\rightarrow}, v_s^{\rightarrow})$ denotes the absolute cosine similarity between the teacher and student principal directions. 
    }
    \label{fig:chaincompfull2}
\end{figure}

\subsection{Visualization of the Latent Reasoning Space ($\S$\ref{sec:visual})} \label{app:visual}

Figures~\ref{fig:chaincompfull1} and \ref{fig:chaincompfull2} show more visualization results of the teacher and student chains in Figure~\ref{fig:chaincomp}. Interactive 3-D plots can be found in our repository.

\section{Related Work} \label{app:relatedwork}

\paragraph{Reasoning in latent spaces.}
Latent reasoning replaces part or all of language CoT with continuous latent states. They do not directly participate in decoding or next-token prediction. Some existing methods employ token-level latent states or alternate between latent and language CoT~\citep{softthinking,softcot,swireasoning,hrpo}. Another line performs compressed latent reasoning with a much shorter latent chain and no language CoT at inference~\citep{coconut,ccot,codi,simcot,pccot,kava,semcot,selr}. We focus on this line as it achieves better token efficiency. 

Latent reasoning can be further divided by training strategies and objectives. (1) \textit{Outcome-rewarding models}  supervise whether the latent chain reaches a correct answer, including SFT objectives like latent language modeling and answer distillation~\citep{codi,pccot}. Some reinforcement learning objectives like variants of group relative policy optimization~\citep{hrpo,colar} are also outcome-rewarding but they are out of scope in this paper. As these objectives give limited guidance to the reasoning space, recent analyses have pointed out their limitations such as homogeneous latent states, semantic drift, and weak causal contribution of latent states~\citep{latentthink,ranktrace,outcomeexploration,simcot,latentsupervision,wider}. 
(2) \textit{Process-rewarding models} actively guide the latent reasoning process during training. For example, curriculum learning methods~\citep{coconut,icot} gradually replace language CoT with latent states to explicitly and sequentially learn the role of each latent state. 
Alignment methods align the intermediate latent states with those from language CoT~\citep{ccot,semcot,kava}, or decode the latent states into text and match the language CoT with language modeling~\citep{simcot,lsrl,selr}. 
However, few process-rewarding methods provide effective supervision from the perspective of reasoning geometry. A similar recent work LoRi~\citep{lori} uses SVD to align the dominant subspace for distillation-based latent SFT. However, it does not establish a connection between the reasoning geometry and reasoning logic. We advocate that the principal direction and the orthogonal subspace should play different supervisory roles in latent reasoning, as they are associated with different types of reasoning logic.

\paragraph{Reasoning geometry and reasoning logic.}

The awareness and utilization of reasoning logic is a key factor in enhancing reasoning ability. 
Early reasoning methods introduce search, branching and backtracking logic via structured CoT reasoning, such as trees~\citep{tot,reschedule} and graphs~\citep{got}. A related motivation also comes from cognitive neuroscience: task-relevant abstract variables in the prefrontal cortex and hippocampus are often organized into low-dimensional, generalizable and nearly orthogonal geometries~\citep{neuralgeometry1,neuralgeometry2,neuralgeometry3}.
Recent studies on LLM representation geometry further connect reasoning and semantic logic with linear directions~\citep{lrh,lrhgeometry,lrhorigins}, step-wise distances~\citep{reasontrajectory}, trajectory curvature~\citep{straighttrajectory,geolan,logicflow,contextcurvature}, etc. Other works show that tokens with related semantics or similar functionality can exhibit shared relative directions or cluster patterns in the high-dimensional space~\citep{emb2emb,craeg}. 
Most of these studies focus on \textit{local geometry} of the latent reasoning chain, while our work studies the global geometry of a latent reasoning chain and its connection with reasoning logic through a geometric decomposition.

\section{Discussion and Limitations} \label{app:discuss}

\subsection{Uniqueness and Orientation of the Principal Direction} \label{app:pdexplain}

We use compact SVD to decompose the reasoning space $\mathcal V:=\operatorname{span}\{v_1,\ldots,v_r\}\subset\mathbb R^d$ into the principal direction $\mathcal{V}^{\rightarrow}:=\operatorname{span}\{v_1\}$ and its orthogonal (complement) subspace $\mathcal{V}^{\perp}:=\operatorname{span}\{v_2,\ldots,v_r\}=\{a\in\mathcal V:v_1^\top a=0\}$ in \eqref{eq:gd}. 
The compact SVD determines $\mathcal{V}^{\rightarrow}$ as an unoriented 1-D subspace. When $\sigma_1>\sigma_2$, $\mathcal{V}^{\rightarrow}$ is unique, and its robustness to perturbations increases with the leading spectral gap $\sigma_1-\sigma_2$. For the vast majority of samples in our analyses, $\sigma_1>\sigma_2$ and often $\sigma_1\gg\sigma_2$; see Figure~\ref{fig:orm}. Thus, the principal direction is stable in most cases. For the few chains with $\sigma_1 \approx \sigma_2$, principal directions can be less reliable, but they still partially carry information of the reasoning threads, inferring negligible influence to latent SFT. 

\begin{annR}Unlike linear vectors used to represent concepts~\citep{lrh,lrhgeometry} whose two orientations have clear meanings, the orientation (sign) of the principal vector $v_1$ is often ambiguous or fragile in the case of reasoning geometry. 
For instance, if the orientation is determined by the direction of the reasoning sequence, it is prone to small perturbations in a zigzagged or looped reasoning chain; its meaning is also ambiguous because of backtracking. Therefore, we do not strictly fix the orientation of the teacher and student principal vectors $\mathcal{V}^{\rightarrow}_t$ and $\mathcal{V}^{\rightarrow}_s$ in $\mathcal{L}_{\mathrm{GD}}$. For the chains shown in Figures~\ref{fig:principal},~\ref{fig:principal2}, etc., we orient $v_1$ so that its projection onto the direction from the first to the last reasoning state is nonnegative, \textit{i.e.}, $v_1^\top(z_K-z_1)\ge 0$, and specifically restrict the cases where the aforementioned ambiguity does not arise.\end{annR}

\subsection{Broader Applications} 

Although we validate the proposed geometric decomposition only in self-distillation-based latent SFT, it has great potential to also be adapted to latent pretraining, reinforcement learning-based post-training and on-policy distillation across different base models. Related concentration phenomena have been observed in language model pretraining and post-training as representation collapse~\citep{ranktrace}, in outcome-based reinforcement learning as a loss of reasoning diversity~\citep{outcomeexploration}, etc. Our strategy may provide an interpretable way to analyze such effects and guide related improvements.

\subsection{Limitations} 

A key limitation of this work is that the understanding of reasoning logic in latent reasoning models remains difficult to verify directly in text. To the best of our knowledge, existing stepwise decoding methods such as~\cite{simcot} decode only mathematical expressions and therefore do not reveal semantic logic. The two methods that decode latent states into language CoTs~\citep{heima,selr} are designed mainly in vision-language settings. More importantly, these decoding methods do not guarantee that CoT text decoded from adjacent latent states forms coherent reasoning logic. Thus, decoding approaches that disentangle logical form from semantic logic are still underexplored for latent reasoning. Consequently, the geometric decomposition currently serves as a geometric interpretation of our proposed method; our empirical studies indicate its logic-preserving property rather than providing explicit textual evidence.
\stopcontents[appendix]

\end{document}